\documentclass[10pt,twocolumn,letterpaper]{article}
\usepackage[T1]{fontenc} %

\usepackage[pagenumbers]{cvpr}      %

\usepackage{cuted} %

\usepackage{currfile} %
\usepackage{multirow} %
\usepackage{algorithm}
\usepackage{algpseudocode}
\usepackage{pifont} %
\usepackage{colortbl} %
\definecolor{resultbest}{RGB}{255,199,206}
\definecolor{resultsecond}{RGB}{221,235,247}

\newtheorem{proposition}{Proposition}

\usepackage{caption} %
\makeatletter
\renewcommand\paragraph{\@startsection{paragraph}{4}{\z@}%
  {0.5em}{-1em}{\normalfont\normalsize\bfseries}}
\makeatother

\ifdefined\standalonesupplement\usepackage{xr-hyper}\fi
\definecolor{cvprblue}{rgb}{0.21,0.49,0.74}
\usepackage[pagebackref,breaklinks,colorlinks,allcolors=cvprblue,hypertexnames=false]{hyperref}

\def\confName{CVPR}
\def\confYear{2027}

\title{OT-Steering: Inference-time Scaling and Steering of Diffusion Models Via Optimal Transport}

\author{%
Qichao Wang$^{1}$\quad Shizhuo Cheng$^{1}$\quad Junyi Zhang$^{1}$\\
Yuanchuan Wang$^{1}$\quad Wenzhe Qian$^{1}$\quad Min Zhang$^{1,2}$\\[3pt]
$^{1}$Zhejiang University\\
$^{2}$Shanghai Institute for Mathematics and Interdisciplinary Sciences\\
{\tt\small qichaowang@zju.edu.cn}
}

\input{appendix_setup}
\begin{document}
\maketitle
\begin{abstract}
Particle-based inference-time steering improves diffusion generation by reallocating computation according to intermediate rewards, but typically overlooks inter-particle geometry.
Reward-driven replacement can therefore discard promising particles whose potential is not yet reflected in their scores.
Our insight is to formulate steering as transport from the current particle distribution to a reward-tilted target distribution.
Accordingly, we propose \textbf{OT-steering}, which uses optimal transport to approach the reward-tilted distribution while controlling geometric cost.
The resulting transport plan provides particle-specific conditional distributions for two steering mechanisms.
\textbf{Discrete Transport Steering (DTS)} realizes transport through resampling or greedy selection based on these conditional distributions, jointly accounting for rewards and geometry.
Its constrained variant incorporates capacity and coverage constraints, offering a flexible design space for diversity and stability.
To extend the framework to flow matching models with deterministic sampling, \textbf{Barycentric Transport Steering (BTS)} constructs barycenters as conditional expectations under the transport plan, enabling directed exploration while retaining the highest-reward particle.
Experiments on SDXL, SD3.5, FLUX.1, and FLUX.2 demonstrate further improvements in generation quality, highlighting the value of particle geometry for inference-time scaling.
\end{abstract}

\begin{figure}[t]
    \centering
    \includegraphics[width=\linewidth]{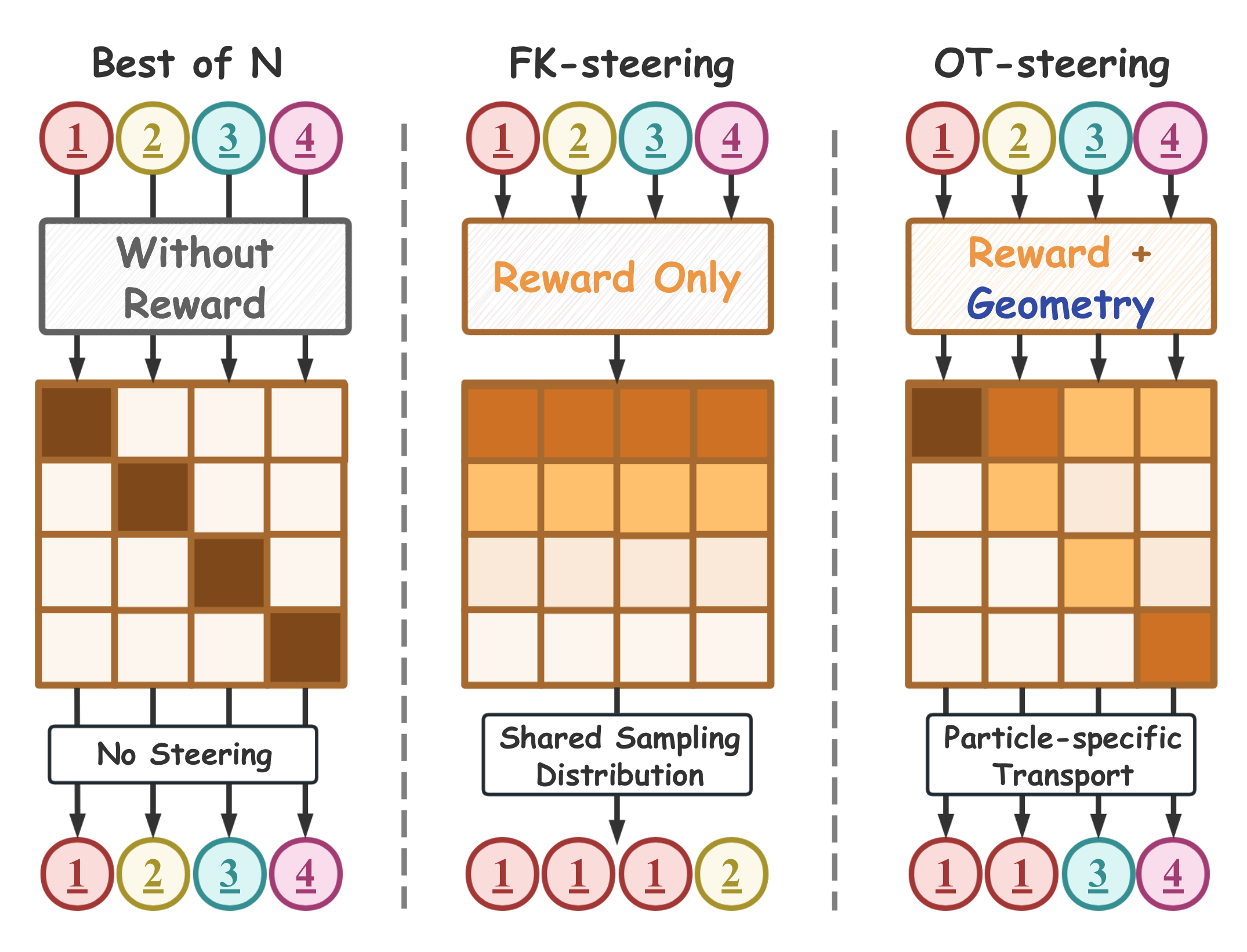}
    \caption{\textbf{Conceptual comparison with existing particle-based methods.} Best-of-$N$ uses no intermediate steering, while FK-steering~\cite{singhal2025general} resamples particles from a shared sampling distribution. OT-steering combines rewards and geometry to construct particle-specific conditional distributions for steering.}
    \label{fig:geometry-reward-motivation}
\end{figure}

\section{Introduction}
\label{sec:introduction}
Pretrained diffusion and flow matching models can synthesize high-quality images, yet their outputs do not consistently satisfy complex compositional requirements or align with user preferences~\cite{rombach2022high,esser2024scaling,flux2024,cai2025z}.
Unlike post-training~\cite{wallace2024diffusion,lu2025inpo,lu2025smoothed,liu2026flow,zheng2026diffusionnft}, inference-time scaling improves image quality by increasing computation during inference.
Recent work~\cite{dhariwal2021diffusion,wang2026dmgd,yu2023freedom,ye2024tfg,feng2023trainingfree} introduces explicit, differentiable reward signals to guide inference, achieving substantial advances in generation quality.
Despite their strong performance, these methods require backpropagation through the reward model, limiting their computational efficiency, applicability, and sampling stability~\cite{jain2026diffusion}.

\begin{figure*}[t]
    \centering
    \includegraphics[width=\textwidth]{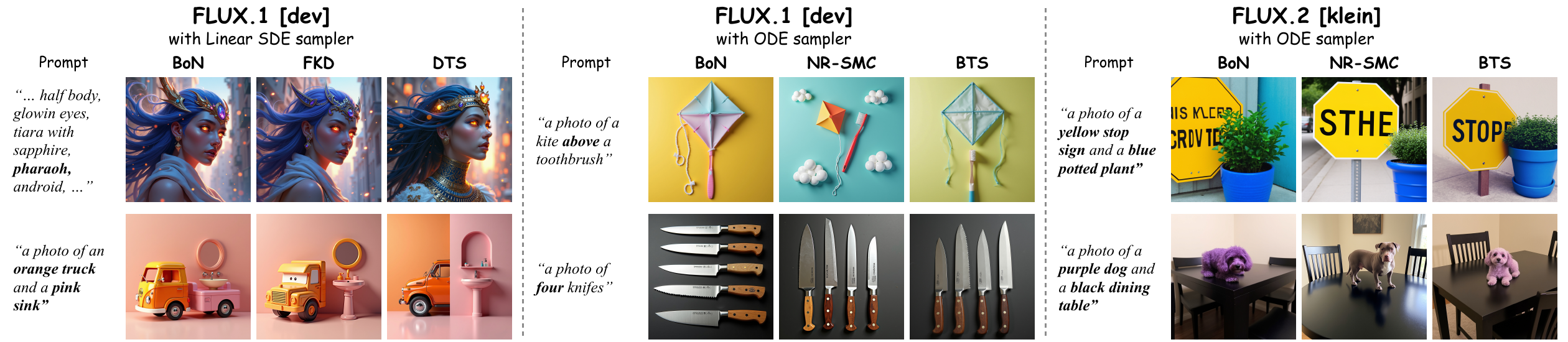}
    \caption{Qualitative comparison on FLUX models~\cite{flux2024,flux-2-2025}. \textbf{Left:} FLUX.1 [dev] with linear SDE sampler~\cite{kim2026inference}. \textbf{Middle:} FLUX.1 [dev] with ODE sampler. \textbf{Right:} FLUX.2 [klein] with ODE sampler. The examples demonstrate improved image quality and prompt adherence.}
    \label{fig:flux-comparison}
\end{figure*}

Particle-based methods offer another attractive approach to inference-time steering. They maintain multiple particles and select the best sample through reward evaluation. Subsequent work uses intermediate rewards to reallocate computation during generation. Search-based methods~\cite{jain2026diffusion,ma2025inference,zhang2026inference,li2024derivative,cao2026chamaileon} use these rewards to prioritize promising sampling trajectories. Sequential Monte Carlo (SMC) methods~\cite{wu2023practical,singhal2025general,shekhar2026vasr,lian2026test,wang2026simple,kim2025test,sabour2025test} instead reweight and resample particles according to intermediate rewards, maintaining exploration while progressively targeting a reward-tilted distribution. These methods accommodate a broader range of reward models~\cite{ma2025hpsv3,xu2023imagereward,wu2023human,kirstain2023pick,pmlr-v139-radford21a}. However, they rely on imperfect intermediate reward estimates and overlook geometric relationships between particles.

Our insight is to formulate particle-based steering as transport from the current particle distribution to a reward-tilted target distribution.
Inspired by optimal transport (OT)~\cite{montesuma2024recent,villani2009optimal,reich2013nonparametric,corenflos2021differentiable}, we introduce particle geometry as the transport cost to optimize transport.
We thus establish \textbf{OT-steering}, a framework whose optimal transport plan induces particle-specific conditional distributions that jointly account for rewards and geometry.
These distributions guide high-reward particles to take over nearby lower-reward particles while limiting disruption to distant particles.
\Cref{fig:geometry-reward-motivation} highlights the conceptual distinction between our framework and existing particle-based methods.

We further build on the transport plan to design steering mechanisms for stochastic and deterministic samplers.
For stochastic samplers, \textbf{Discrete Transport Steering (DTS)} replaces a shared sampling distribution with particle-specific conditional distributions, enabling reward- and geometry-guided discrete steering.
On this basis, DTS supports both SMC-style resampling and search-style deterministic steering.
We further introduce capacity and coverage constraints to jointly regulate steering across particles, providing a flexible design space for diversity and stability.

Under deterministic sampling, copies of the same particle follow identical sampling trajectories, preventing discrete steering from creating new sampling branches~\cite{lian2026test}.
To address this, we introduce \textbf{Barycentric Transport Steering (BTS)}, which uses the conditional expectation of clean predictions under the transport plan to construct transport barycenters.
These barycenters move particles towards high-reward regions according to their geometric relationships, enabling exploration beyond particle replication.

We evaluate our framework on two datasets using four diffusion and flow matching models under stochastic and deterministic sampling. Compared with best-of-$N$ with the base models, DTS and BTS improve ImageReward by up to 6.25\% and 5.89\%, respectively, with BTS also improving GenEval by up to 3.27\%. \Cref{fig:flux-comparison} presents qualitative results on FLUX models, showing improvements in object counts, attribute binding, and text rendering.

Our contributions are threefold:
\begin{itemize}
    \item We propose \textbf{OT-steering}, a unified optimal transport framework that jointly models particle rewards and geometry for inference-time steering.
    \item We develop \textbf{DTS} and \textbf{BTS} for geometry-aware particle steering, supporting stochastic and deterministic sampling within a shared transport framework.
    \item We provide theoretical motivation and error analysis for \textbf{OT-steering}. Diverse experiments on four diffusion and flow matching backbones demonstrate stronger reward alignment and improved generation quality with modest additional computational overhead.
\end{itemize}

\section{Related Work}
\label{sec:related-work}
Inference-time scaling improves diffusion generation by increasing inference computation. Steering progressively guides generation towards reward-defined objectives without modifying model parameters. Steering can be categorized into gradient-based and particle-based methods.

\paragraph{Gradient-based Methods.}
These methods steer denoising through gradients of differentiable guidance objectives.
FreeDoM~\cite{yu2023freedom} incorporates energy gradients derived from pretrained networks into diffusion sampling to enforce conditional constraints.
TFG~\cite{ye2024tfg} formulates training-free guidance within a unified framework and develops a systematic strategy for selecting guidance hyperparameters.
These methods require differentiable objectives and risk driving sampling trajectories off the data manifold.

\paragraph{Particle-based Methods.}
Particle-based methods evaluate particles using rewards and reallocate computation towards promising particles.
Search-based methods such as BFS~\cite{zhang2026inference} use intermediate rewards to prioritize promising sampling trajectories.
SMC-based methods implement steering by alternating propagation, weighting, and resampling.
FK-steering~\cite{singhal2025general} uses reward-derived potentials to target a reward-tilted distribution, while VASR~\cite{shekhar2026vasr} combines variance-aware mass allocation with systematic resampling.
PSP~\cite{guimaraes2026inference} introduces a pruning strategy to further adjust computational budget allocation.
Noise-rejuvenated SMC (NR-SMC)~\cite{lian2026test} extends particle exploration to deterministic flow samplers by reconstructing resampled particles with fresh noise.
These methods rely only on reward models and overlook particle geometry.
OT-steering jointly models reward marginals and geometric costs for particle-specific steering through DTS and BTS.

\section{Preliminaries}
\label{sec:preliminaries}

\subsection{Diffusion and Flow Matching Models}
\label{sec:prelim-diffusion}
Given a prompt $c$, diffusion models~\cite{ho2020denoising} generate samples by progressively denoising Gaussian noise.
Using the DDIM formulation~\cite{song2020denoising}, the update from step $t$ to $t-1$ is
\begin{equation}
    x_{t-1}=\sqrt{\bar\alpha_{t-1}}\,\hat x_{0\mid t}
    +\sqrt{1-\bar\alpha_{t-1}-\sigma_t^2}\,\hat\epsilon_t+\sigma_t\xi,
    \label{eq:prelim-diffusion-sde}
\end{equation}
where $\bar\alpha_t$ is the cumulative signal retention coefficient, $\hat\epsilon_t=\epsilon_\theta(x_t,t,c)$ is the predicted noise, and $\hat x_{0\mid t}$ is the predicted clean sample.
$\xi\sim\mathcal N(0,I)$ is fresh Gaussian noise and $\sigma_t$ controls its strength.
Setting $\sigma_t=0$ yields deterministic sampling, while $\sigma_t>0$ yields stochastic sampling.

Flow-matching models~\cite{lipman2022flow,liu2022flow} learn a velocity field along a data--noise interpolation:
\begin{equation}
    x_t=(1-t)x_0+t\epsilon,\qquad \epsilon\sim\mathcal{N}(0,I).
    \label{eq:prelim-flow-interpolation}
\end{equation}
The training objective is $\mathcal{L}_{\mathrm{FM}}=\mathbb{E}[\|v_\theta(x_t,t,c)-(\epsilon-x_0)\|_2^2]$, with $t\sim\mathcal{U}(0,1)$.
Using an Euler step, deterministic sampling updates the state as
\begin{equation}
    x_{t-1}=x_t-\Delta t\,v_\theta(x_t,t,c),
    \label{eq:prelim-flow-ode}
\end{equation}
where $\Delta t>0$ is the sampling step size and $t-1$ denotes the next sampling step towards data.
Starting from Gaussian noise, each initial noise sample and prompt determines a fixed sampling trajectory.

\subsection{Optimal Transport}
\label{sec:prelim-ot}
Given two discrete probability vectors $a\in\Delta_n$ and $b\in\Delta_m$, and a cost matrix $C\in\mathbb{R}^{n\times m}$, optimal transport (OT)~\cite{villani2009optimal} seeks a plan that minimizes the total transport cost:
\begin{equation}
    \pi^\star=\arg\min_{\pi\in\Pi(a,b)}\langle\pi,C\rangle,
    \label{eq:prelim-ot}
\end{equation}
where $\Delta_n$ denotes the probability simplex, $\Pi(a,b)$ contains nonnegative plans with row and column sums $a$ and $b$, and $\langle\cdot,\cdot\rangle$ denotes the matrix inner product.
The marginals specify how much mass to transport, while $C_{ij}$ specifies the cost of moving unit mass from point $i$ to point $j$.

Solving exact OT can be computationally expensive, motivating its entropically regularized form:
\begin{equation}
    \pi_\varepsilon^\star=\arg\min_{\pi\in\Pi(a,b)}
    \langle\pi,C\rangle-\varepsilon H(\pi),
    \label{eq:prelim-entropic-ot}
\end{equation}
where $H(\pi)=-\sum_{i,j}\pi_{ij}\log\pi_{ij}$ is the entropy of the plan and $\varepsilon>0$ controls the regularization strength.
This problem can be solved efficiently using the Sinkhorn algorithm~\cite{cuturi2013sinkhorn}, which alternately rescales the rows and columns of the transport plan to satisfy the prescribed marginals.

\section{Method}
\label{sec:method}

\begin{figure*}[t]
    \centering
    \includegraphics[width=\textwidth]{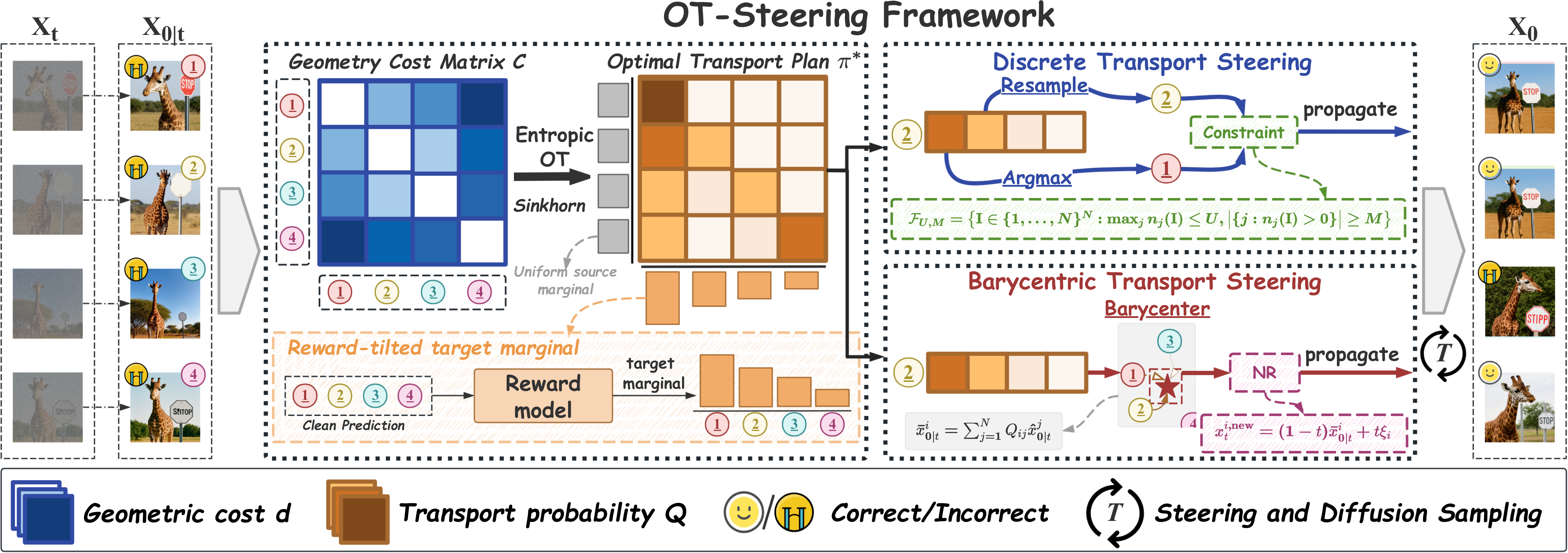}
    \caption{Overview of \textbf{OT-steering} with the example prompt: ``a photo of a \textbf{brown giraffe} and a \textbf{white stop sign}.'' Rewards and geometry determine an optimal transport plan that induces particle-specific conditional distributions. These distributions guide discrete updates through \textbf{Discrete Transport Steering (DTS)} or barycentric exploration through \textbf{Barycentric Transport Steering (BTS)}.}
    \label{fig:ot-pipeline}
\end{figure*}

Given a reward model $r(x_0,c)$, particle-based steering uses intermediate reward evaluations to guide particle selection during generation.
These rewards indicate particle quality but do not capture geometric relationships between particles.
Our core \textbf{insight} is to formulate particle-based diffusion steering as optimal transport, unifying reward guidance and particle geometry within a single framework.
Accordingly, we first establish the OT-steering framework (\cref{sec:steering-ot}), then design its steering mechanisms (\cref{sec:dta,sec:bta}). We also provide a brief theoretical analysis of OT-steering (\cref{sec:theory}).

\subsection{Diffusion Steering as Optimal Transport}
\label{sec:steering-ot}

For particles $\{x_t^i\}_{i=1}^{N}$ at steering step $t$, we obtain their clean predictions $\{\hat{x}_{0\mid t}^i\}_{i=1}^{N}$ and define the source measure as the uniform empirical distribution on these predictions:
\begin{equation}
    \mu_t=\sum_{i=1}^{N}a_i\delta_{\hat{x}_{0\mid t}^{i}},
    \qquad a_i=\frac{1}{N}.
    \label{eq:steering-discrete-measures}
\end{equation}
where $\delta_{\hat{x}_{0\mid t}^{i}}$ denotes the Dirac measure at the clean prediction $\hat{x}_{0\mid t}^{i}$, and $a_i$ is its source marginal mass.

We construct the target distribution by exponentially tilting the source marginal towards higher-reward particles:
\begin{equation}
    \nu_t=\sum_{j=1}^{N}b_j\delta_{\hat{x}_{0\mid t}^{j}},
    \qquad b_j=\frac{a_j\exp(\beta\tilde r_j)}{\sum_{\ell=1}^{N}a_\ell\exp(\beta\tilde r_\ell)}.
    \label{eq:smoothed-source-marginal}
\end{equation}
where $\tilde r_j$ is obtained by z-score normalization of rewards $r_j=r(\hat{x}_{0\mid t}^j,c)$ across the current particles, and $\beta>0$ controls reward sensitivity. To control reliance on uncertain intermediate rewards, we smooth the target distribution by mixing it with the uniform source distribution:
\begin{equation}
    b^\alpha=a+(1-\alpha)(b-a),\qquad \alpha\in[0,1].
    \label{eq:target-marginal-smoothing}
\end{equation}
Inspired by transport-based particle filtering~\cite{reich2013nonparametric}, we formulate generative steering as transport from the current particle distribution to a reward-tilted target. Distinct from prior work~\cite{singhal2025general}, our insight is to realize this transport with minimal geometric cost. With geometric cost $C_{ij}=d(\hat{x}_{0\mid t}^{i},\hat{x}_{0\mid t}^{j})$ between support points, we formulate steering as an entropic optimal transport problem~\cite{cuturi2013sinkhorn}:
\begin{equation}
    \pi_t^\star=\arg\min_{\pi\in\Pi(a,b^\alpha)}
    \langle\pi,C\rangle-\varepsilon H(\pi).
    \label{eq:steering-ot-plan}
\end{equation}
The transport plan $\pi_t^\star$ specifies how mass is transported from each source particle to the target distribution based on reward and geometry.
It provides particle-specific conditional distributions in place of a shared sampling distribution.
Intuitively, it encourages high-reward particles to take over nearby lower-reward particles.
This design aims to encourage exploration of high-reward regions while preserving rare particles whose reward rankings may reverse later in sampling.
We define a particle-specific steering operator to realize the transport plan:
\begin{equation}
    x_t^{i,\mathrm{new}}=\operatorname{Steer}\!\left(\{x_t^\ell\}_{\ell=1}^{N},Q_{i:}\right),
    \qquad Q_{ij}=\frac{\pi_{t,ij}^\star}{a_i},
    \label{eq:transport-steering}
\end{equation}
where $Q_{i:}$ gives the conditional probabilities for updating particle $i$.
This establishes a unified framework and design space for inference-time scaling and steering of diffusion models, which we call \textbf{OT-steering}.
We illustrate the OT-steering framework in \cref{fig:ot-pipeline} and provide its algorithmic procedure in \cref{sec:implementation-details}.

\subsection{Discrete Transport Steering}
\label{sec:dta}
Particle-based steering makes a discrete choice of which particles to propagate~\cite{singhal2025general}.
In our optimal transport framework, the transport plan induces a particle-specific conditional distribution $Q_{i:}$ for each source particle.
These distributions incorporate both rewards and geometric relationships into discrete steering, providing a common basis for different particle selection mechanisms.
We refer to this formulation as Discrete Transport Steering (DTS):
\begin{equation}
    p_Q(\mathbf I)=\prod_{i=1}^{N}Q_{iI_i},\qquad
    x_t^{i,\mathrm{new}}\leftarrow x_t^{I_i}.
    \label{eq:dts-joint-draft}
\end{equation}
where $\mathbf I=(I_1,\ldots,I_N)$ collects the target indices and $p_Q$ denotes their joint distribution under independent sampling from $Q_{i:}$.
DTS can be implemented by conditional resampling, preserving the target marginal in expectation:
\begin{equation}
    I_i\sim\operatorname{Categorical}(Q_{i:}),\qquad
    x_t^{i,\mathrm{new}}\leftarrow x_t^{I_i}.
    \label{eq:dts-conditional-resampling-draft}
\end{equation}
where $\operatorname{Categorical}(Q_{i:})$ samples target index $j$ with probability $Q_{ij}$.
In practice, with a small number of particles, the conditional distributions often exhibit a dominant particle.
Inspired by search-based methods~\cite{zhang2026inference,jain2026diffusion}, we use greedy selection based on maximization (Max) to further strengthen reward tilting and eliminate the randomness introduced by resampling:
\begin{equation}
    I_i^\star=\arg\max_j Q_{ij},\qquad
    x_t^{i,\mathrm{new}}\leftarrow x_t^{I_i^\star}.
    \label{eq:dts-max-draft}
\end{equation}
Both realizations use the same geometry-aware conditional distributions.
\Cref{sec:additional-results} further examines the roles of both designs through experiments.

We introduce constrained DTS (C-DTS) to extend independent particle steering to joint regulation of the steering configuration.
Let $n_j(\mathbf I)=\sum_i\mathbf1[I_i=j]$ count the source particles transported to target particle $j$.
We introduce a \textbf{\textit{capacity constraint}} that limits this count to $\mathbf U$, and a \textbf{\textit{coverage constraint}} that retains at least $\mathbf M$ distinct particles.
These constraints define the feasible set
\begin{equation}
\begin{split}
&\mathcal F_{\mathbf U,\mathbf M}=\bigl\{\mathbf I\in\{1,\ldots,N\}^{N}:\\
&\quad\max_j n_j(\mathbf I)\le \mathbf U,
\bigl|\{j:n_j(\mathbf I)>0\}\bigr|\ge \mathbf M\bigr\}.
\end{split}
\label{eq:dts-feasible-draft}
\end{equation}

C-DTS restricts steering to feasible configurations.
Its resampling realization can be implemented through rejection sampling, while its Max realization can be formulated as a constrained optimization problem.
C-DTS controls particle concentration under either realization, offering a flexible design space for diversity and stability.
We provide further implementation details of C-DTS in \cref{sec:implementation-details}.

\subsection{Barycentric Transport Steering}
\label{sec:bta}
Flow matching models typically use ODE solvers for high-quality image generation~\cite{liu2022flow,flux2024}.
Traditional particle-based steering relies on stochastic transitions to branch into distinct sampling trajectories, a mechanism that breaks down under deterministic dynamics~\cite{kim2026inference}.
Our insight is to use the conditional expectation under the transport plan to guide particle evolution, incorporating information from multiple particles according to their conditional transport probabilities.
We introduce Barycentric Transport Steering (BTS), which steers particles through transport barycenters:
\begin{equation}
    \bar{x}_{0\mid t}^{i}
    =\mathbb E_{j\sim Q_{i:}}\!\left[\hat{x}_{0\mid t}^{j}\right]
    =\sum_{j=1}^{N}Q_{ij}\hat{x}_{0\mid t}^{j},\quad i\ne i^\star.
    \label{eq:bta-barycenter}
\end{equation}
where $i^\star=\arg\max_j r_j$. To ensure stability, we retain $x_t^{i^\star}$ to avoid perturbing the highest-reward particle. For the remaining particles, we apply BTS to enable directed exploration. Intuitively, BTS guides lower-reward particles to evolve towards high-reward regions, enabling additional exploration beyond deterministic sampling.
Barycentric transport is defined in the clean latent space, whereas the sampling dynamics require states at time $t$.
Inspired by noise rejuvenation~\cite{lian2026test}, we use the linear interpolation in \cref{eq:prelim-flow-interpolation} to reconstruct \mbox{particles at time $t$}:
\begin{equation}
    x_t^{i,\mathrm{new}}=(1-t)\bar{x}_{0\mid t}^{i}+t\xi_i,
    \qquad \xi_i\overset{\mathrm{i.i.d.}}{\sim}\mathcal{N}(0,I).
    \label{eq:bta-renoise}
\end{equation}
BTS also inherits the exploration benefit of noise rejuvenation, enabling stochastic exploration through reconstruction with independent noise even when barycenters coincide.

\subsection{Theoretical Analysis}
\label{sec:theory}
OT-steering views steering as transport from the current particle distribution to a reward-tilted target. This perspective allows us to analyze the resulting reward gain and the role of geometry. Detailed proofs are provided in \cref{sec:transport-proofs}.

\begin{proposition}[Reward gain through transport]
\label{prop:reward-new}
For $\beta>0$ and $\alpha\in[0,1]$, exact transport from the source $\mu_t$ to the smoothed reward-tilted target $\nu_t^\alpha=(1-\alpha)\nu_t+\alpha\mu_t$ yields the following reward gain:
\begin{equation}
 \Delta_R=\frac{1-\alpha}{\beta}[\mathrm{KL}(\nu_t\Vert\mu_t)+\mathrm{KL}(\mu_t\Vert\nu_t)]\ge0,
 \label{eq:reward-gain-new}
\end{equation}
where $\Delta_R=\mathbb E_{\nu_t^\alpha}[\tilde r]-\mathbb E_{\mu_t}[\tilde r]$, and $\mathrm{KL}(\cdot\Vert\cdot)$ denotes the Kullback--Leibler divergence.
\end{proposition}
Proposition~\ref{prop:reward-new} explains the reward gain from transport to the reward-tilted target marginal. When intermediate rewards consistently identify promising particles, successive transport steps guide the population towards high-reward regions. Existing particle-based methods correspond to specific forms of transport~\cite{singhal2025general}. Furthermore, OT-steering incorporates particle geometry into the transport cost, yielding the geometric control established below.

\begin{proposition}[Geometric control]
\label{prop:geometry-new}
Let $Q$ denote the conditional distributions induced by the entropic optimal transport plan with regularization $\varepsilon>0$. For source particles $i,k$ and target particles $j,\ell$, the two transport pairings $(i\to j,k\to\ell)$ and $(i\to\ell,k\to j)$ satisfy
\begin{equation}
 \frac{Q_{ij}Q_{k\ell}}{Q_{i\ell}Q_{kj}}
 =\exp\!\left(\frac{C_{i\ell}+C_{kj}-C_{ij}-C_{k\ell}}{\varepsilon}\right).
 \label{eq:geometry-selectivity-new}
\end{equation}
For symmetric costs with zero diagonal, self-transport $(i\to i,k\to k)$ and reciprocal transport $(i\to k,k\to i)$ satisfy
\begin{equation}
 \frac{Q_{ii}Q_{kk}}{Q_{ik}Q_{ki}}
 =\exp\!\left(\frac{2C_{ik}}{\varepsilon}\right).
 \label{eq:geometry-reciprocal-new}
\end{equation}
\end{proposition}
Proposition~\ref{prop:geometry-new} shows that optimal transport favors lower-cost pairings while preserving the reward-tilted marginal. Geometry gives lower-cost pairings an exponentially larger product of conditional transport probabilities and favors self-transport over reciprocal transfer between dissimilar particles. Following transport-based particle filtering~\cite{reich2013nonparametric,corenflos2021differentiable}, OT-steering can further accommodate SMC by reversing the transport direction, retaining unbiased conditional resampling and asymptotic consistency for the corresponding reward targets. See \cref{sec:transport-proofs} for further discussion.

With finitely many particles, practical steering realizations introduce discrepancies from the ideal transport target. We use the Wasserstein distance to provide a unified perspective on these realization errors.

\begin{proposition}[Steering realization error]
\label{prop:unified-new}
Let $\widehat\nu_t$ be the realized particle distribution. If the standardized reward $\tilde r$ is $L$-Lipschitz, then
\begin{equation}
 \mathbb E_{\widehat\nu_t}[\tilde r]-\mathbb E_{\mu_t}[\tilde r]
 \ge\Delta_R-LW(\widehat\nu_t,\nu_t^\alpha).
 \label{eq:unified-error-new}
\end{equation}
where $W$ denotes the Wasserstein distance.
\end{proposition}
Based on Proposition~\ref{prop:unified-new}, we analyze the realization errors of DTS and BTS. Specifically, we examine how conditional resampling, greedy selection, and barycentric updates approximate transport and analyze their error bounds. \Cref{sec:transport-proofs} provides derivations and analysis.

\begin{table*}[t]
    \centering
    \caption{Comparison with stochastic samplers with 4 particles on the GenEval dataset and the ImageReward dataset using SDXL~\cite{podell2024sdxl} and FLUX.1 [dev]~\cite{flux2024} with linear SDE. We report metrics for the final particle with the highest ImageReward score and the mean runtime with standard deviation over ImageReward dataset. We highlight the \protect\colorbox{resultbest}{top} and \protect\colorbox{resultsecond}{second} highest results within each column.}
    \label{tab:sdxl-main}
    \begingroup
    \small
    \setlength{\tabcolsep}{2.2pt}
    \renewcommand{\arraystretch}{1.15}
    \begin{tabular*}{\textwidth}{@{\extracolsep{\fill}}l*{11}{c}@{}}
        \toprule
        & \multicolumn{8}{c}{GenEval dataset} & \multicolumn{2}{c}{ImageReward dataset} & \multirow{2}{*}{\shortstack{Time$\downarrow$\\(s/prompt)}} \\
        \cmidrule(lr){2-9}\cmidrule(lr){10-11}
        Method
        & ImageReward$\uparrow$ & Single$\uparrow$
        & Two$\uparrow$
        & Counting$\uparrow$ & Colors$\uparrow$ & Position$\uparrow$
        & Color Attr.$\uparrow$
        & Overall$\uparrow$
        & ImageReward$\uparrow$ & HPS$\uparrow$ & \\
        \midrule
        \multicolumn{12}{@{}l}{\textbf{\textit{SDXL~\cite{podell2024sdxl}}}} \\
        \midrule
        BoN         & 1.2783 & \cellcolor{resultbest}1.0000 & \cellcolor{resultbest}0.9091 & 0.5625 & \cellcolor{resultsecond}0.9043 & 0.1500 & 0.3200 & 0.6410 & 1.2736 & 0.3019 & $41.13_{\pm 0.25}$ \\
        FKD~\cite{singhal2025general}         & 1.2878 & \cellcolor{resultbest}1.0000 & 0.8485 & \cellcolor{resultsecond}0.6250 & \cellcolor{resultsecond}0.9043 & 0.1500 & 0.3200 & 0.6413 & 1.3105 & 0.3022 & $48.26_{\pm 0.58}$ \\
        BFS~\cite{zhang2026inference}         & 1.3349 & \cellcolor{resultbest}1.0000 & \cellcolor{resultbest}0.9091 & 0.5875 & \cellcolor{resultsecond}0.9043 & \cellcolor{resultbest}0.1700 & 0.3700 & 0.6568 & 1.3523 & 0.3023 & $48.27_{\pm 0.40}$ \\
        VASR~\cite{shekhar2026vasr}        & 1.3213 & \cellcolor{resultbest}1.0000 & 0.8182 & 0.5750 & \cellcolor{resultbest}0.9255 & \cellcolor{resultsecond}0.1600 & 0.3800 & 0.6431 & \cellcolor{resultbest}1.3668 & 0.2864 & $46.27_{\pm 0.27}$ \\
        \midrule
        DTS         & \cellcolor{resultsecond}1.3352 & \cellcolor{resultbest}1.0000 & \cellcolor{resultsecond}0.8586 & \cellcolor{resultbest}0.6375 & 0.8830 & \cellcolor{resultsecond}0.1600 & \cellcolor{resultbest}0.4300 & \cellcolor{resultbest}0.6615 & 1.3532 & \cellcolor{resultsecond}0.3035 & $46.38_{\pm 0.35}$ \\
        C-DTS       & \cellcolor{resultbest}1.3361 & \cellcolor{resultbest}1.0000 & \cellcolor{resultsecond}0.8586 & \cellcolor{resultbest}0.6375 & 0.8830 & \cellcolor{resultsecond}0.1600 & \cellcolor{resultsecond}0.4200 & \cellcolor{resultsecond}0.6598 & \cellcolor{resultsecond}1.3590 & \cellcolor{resultbest}0.3039 & $48.13_{\pm 0.66}$ \\
        \midrule
        \multicolumn{12}{@{}l}{\textbf{\textit{FLUX.1 [dev]~\cite{flux2024} with linear SDE}}} \\
        \midrule
        BoN & 1.3536 & \cellcolor{resultsecond}0.9875 & \cellcolor{resultsecond}0.8788 & \cellcolor{resultsecond}0.8250 & 0.7766 & \cellcolor{resultsecond}0.2400 & \cellcolor{resultbest}0.5600 & 0.7113 & 1.3002 & 0.3071 & $109.05_{\pm 0.35}$ \\
        FKD~\cite{singhal2025general} & 1.3611 & \cellcolor{resultsecond}0.9875 & \cellcolor{resultbest}0.8889 & \cellcolor{resultsecond}0.8250 & 0.7872 & \cellcolor{resultbest}0.2500 & \cellcolor{resultsecond}0.5500 & 0.7148 & 1.3155 & 0.3069 & $110.38_{\pm 0.44}$ \\
        \midrule
        DTS & \cellcolor{resultsecond}1.4014 & \cellcolor{resultbest}1.0000 & \cellcolor{resultbest}0.8889 & \cellcolor{resultbest}0.8375 & \cellcolor{resultsecond}0.8085 & \cellcolor{resultsecond}0.2400 & \cellcolor{resultbest}0.5600 & \cellcolor{resultsecond}0.7225 & \cellcolor{resultbest}1.3516 & \cellcolor{resultsecond}0.3084 & $110.32_{\pm 0.42}$ \\
        C-DTS & \cellcolor{resultbest}1.4015 & \cellcolor{resultbest}1.0000 & \cellcolor{resultbest}0.8889 & \cellcolor{resultbest}0.8375 & \cellcolor{resultbest}0.8191 & 0.2300 & \cellcolor{resultbest}0.5600 & \cellcolor{resultbest}0.7226 & \cellcolor{resultsecond}1.3456 & \cellcolor{resultbest}0.3089 & $111.37_{\pm 1.52}$ \\
        \bottomrule
    \end{tabular*}
    \endgroup
\end{table*}

\begin{table*}[t]
    \centering
    \caption{Comparison with deterministic samplers with 4 particles on the GenEval dataset using SD3.5 Medium~\cite{esser2024scaling}, FLUX.1 [dev]~\cite{flux2024}, and FLUX.2 [klein]~\cite{flux-2-2025}. GenEval denotes the overall score. We report metrics for the final particle with the highest ImageReward score and the mean runtime with standard deviation over GenEval dataset. We highlight the \protect\colorbox{resultbest}{top} and \protect\colorbox{resultsecond}{second} highest results within each column.}
    \label{tab:flow-models-geneval}
    \begingroup
    \small
    \setlength{\tabcolsep}{2.5pt}
    \renewcommand{\arraystretch}{1.15}
    \begin{tabular*}{\textwidth}{@{\extracolsep{\fill}}l*{9}{c}@{}}
        \toprule
        & \multicolumn{3}{c}{\textbf{\textit{SD3.5 Medium~\cite{esser2024scaling}}}}
        & \multicolumn{3}{c}{\textbf{\textit{FLUX.1 [dev]~\cite{flux2024}}}}
        & \multicolumn{3}{c}{\textbf{\textit{FLUX.2 [klein]~\cite{flux-2-2025}}}} \\
        \cmidrule(lr){2-4}\cmidrule(lr){5-7}\cmidrule(l){8-10}
        Method & GenEval$\uparrow$ & ImageReward$\uparrow$ & Time$\downarrow$ & GenEval$\uparrow$ & ImageReward$\uparrow$ & Time$\downarrow$ & GenEval$\uparrow$ & ImageReward$\uparrow$ & Time$\downarrow$ \\
        \midrule
        BoN & 0.7408 & 1.3438 & $41.40_{\pm 0.35}$ & \cellcolor{resultsecond}0.7066 & 1.3406 & $108.80_{\pm 0.86}$ & 0.7996 & \cellcolor{resultsecond}1.3800 & $81.47_{\pm 0.69}$ \\
        NR-SMC~\cite{lian2026test} & \cellcolor{resultbest}0.7565 & \cellcolor{resultsecond}1.3537 & $50.07_{\pm 0.49}$ & 0.7007 & \cellcolor{resultsecond}1.3422 & $126.79_{\pm 1.62}$ & \cellcolor{resultsecond}0.8128 & 1.3771 & $98.07_{\pm 0.80}$ \\
        \midrule
        BTS & \cellcolor{resultsecond}0.7558 & \cellcolor{resultbest}1.4005 & $49.85_{\pm 0.42}$ & \cellcolor{resultbest}0.7105 & \cellcolor{resultbest}1.4195 & $127.10_{\pm 1.32}$ & \cellcolor{resultbest}0.8323 & \cellcolor{resultbest}1.4145 & $98.95_{\pm 0.44}$ \\
        \bottomrule
    \end{tabular*}
    \endgroup
\end{table*}

\section{Experiments}
\label{sec:experiments}

\begin{figure*}[t]
    \centering
    \includegraphics[width=\textwidth]{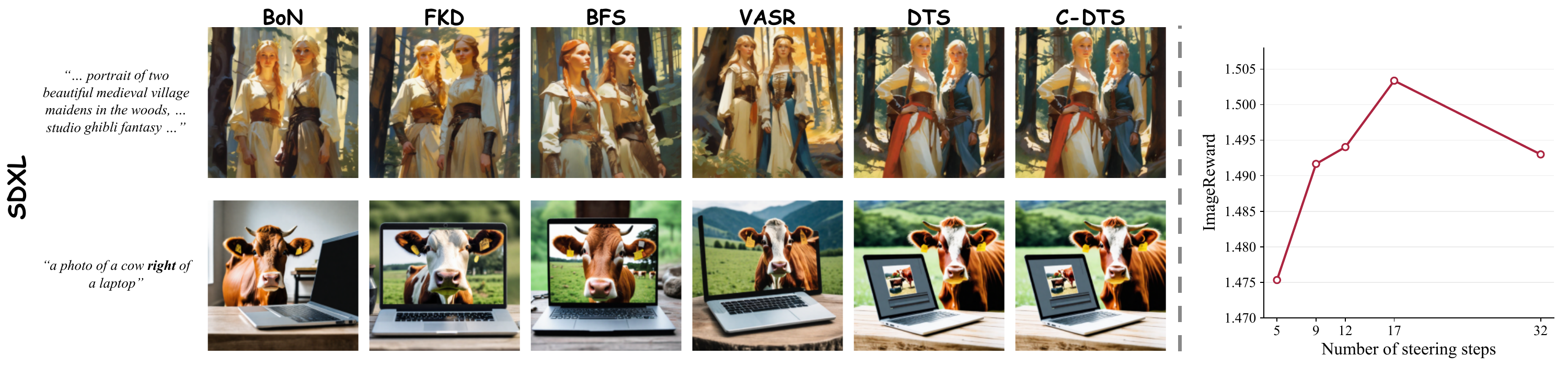}
    \caption{\textbf{Left:} qualitative comparison of best-of-$N$, FK-steering~\cite{singhal2025general}, BFS~\cite{zhang2026inference}, VASR~\cite{shekhar2026vasr}, DTS, and C-DTS on SDXL~\cite{podell2024sdxl}. Prompts are from the ImageReward dataset~\cite{xu2023imagereward} (top) and the GenEval dataset~\cite{ghosh2023geneval} (bottom). \textbf{Right:} ImageReward of C-DTS versus the number of steering steps on 100 test prompts from the ImageReward dataset.}
    \label{fig:sdxl-comparison}
\end{figure*}

We evaluate OT-steering on text-to-image generation and explore its design space.
All experiments are conducted on a single NVIDIA A800 GPU with 80 GB of memory.
In particular, we investigate the following questions:
(1) Does OT-steering improve inference-time scaling for diffusion models (\cref{tab:sdxl-main,tab:sdxl-particle-count}; \cref{fig:sdxl-comparison})?
(2) Can OT-steering extend to flow matching models (\cref{tab:flow-models-geneval}; \cref{fig:flux-comparison})?
(3) How do geometric costs and steering mechanisms contribute to effectiveness and stability (\crefrange{tab:geometry-mechanism-ablation}{tab:dts-parameter-cost-ablation})?

\subsection{Experimental Setup}
\label{sec:experimental-setup}
\paragraph{Benchmarks and metrics.}
Following FK-steering~\cite{singhal2025general}, we evaluate on GenEval~\cite{ghosh2023geneval} (553 prompts) and the ImageReward dataset~\cite{xu2023imagereward} (466 prompts).
We use ImageReward~\cite{xu2023imagereward} as both the guidance reward and an evaluation metric to assess reward alignment.
We use the cosine distance between predicted clean latents as the geometric metric.
On GenEval, we report the scores for all six tasks and their macro-average.
We additionally evaluate image quality using HPSv2.1~\cite{wu2023human}.
We report all metrics on the final particle with the highest ImageReward score.
We report mean end-to-end inference time in seconds per prompt to compare computational efficiency.
All experiments across all backbone models use a single fixed random seed.

\paragraph{Baselines.}
For stochastic samplers, we use SDXL~\cite{podell2024sdxl} and FLUX.1 [dev]~\cite{flux2024} with a linear SDE sampler~\cite{kim2026inference} as backbones, comparing against best-of-$N$ (BoN) and FK-steering (FKD)~\cite{singhal2025general}.
On SDXL, we additionally compare against state-of-the-art (SOTA) search-based BFS~\cite{zhang2026inference} and SMC-based VASR~\cite{shekhar2026vasr}.
For deterministic samplers, we use SD3.5 Medium~\cite{esser2024scaling}, FLUX.1 [dev]~\cite{flux2024}, and FLUX.2 [klein]~\cite{flux-2-2025} as backbones, comparing against best-of-$N$ and the SOTA noise-rejuvenated SMC method (NR-SMC)~\cite{lian2026test}.
\Cref{sec:implementation-details} provides baseline reproduction details.

\subsection{Comparison with Stochastic Samplers}
\label{sec:comparison}

We use 100-step SDE sampling for SDXL and 50-step linear SDE sampling for FLUX.1 [dev].
Following FK-steering~\cite{singhal2025general}, we apply five steering steps.
We set $\alpha=0.25$ for SDXL and $0.1$ for FLUX.1 [dev], with $\beta=1$ for both.
With four particles, C-DTS uses only the capacity constraint $U=3$.
See \cref{sec:implementation-details} for further parameter settings.

On SDXL, \cref{tab:sdxl-main} shows improved reward alignment across both datasets.
Our methods achieve the highest ImageReward scores on the GenEval dataset and are surpassed only by the SOTA baseline VASR on the ImageReward dataset.
Our methods also achieve the highest overall GenEval and HPS scores.
On the challenging counting and color-attribute tasks, DTS reaches 63.75\% and 43.00\%, with gains of \textbf{1.25\%} and \textbf{5.00\%} over the strongest baselines, respectively.
These results show that OT-steering improves reward alignment, image quality, and compositional generation.
We present qualitative comparisons in \cref{fig:sdxl-comparison}.

These gains extend to flow matching models.
On FLUX.1 [dev], our methods improve ImageReward by up to \textbf{3.95\%} over best-of-$N$.
Our methods also achieve the best GenEval and HPS scores.
DTS and C-DTS have runtimes comparable to existing particle-based methods on both SDXL and FLUX.1 [dev].
Optimal transport and constrained steering improve generation at little extra cost.

Overall, both DTS and C-DTS improve steering performance.
With few particles, DTS and C-DTS yield similar highest-reward particles and thus comparable top-1 performance.
C-DTS further improves particle diversity and steering stability.
\Cref{sec:additional-results} further examines our methods through qualitative comparisons, cross-seed experiments, pruning comparisons, and diversity evaluations.

\subsection{Comparison with Deterministic Samplers}
\label{sec:deterministic-comparison}
We use 50-step ODE sampling and a smoothing coefficient of $\alpha=0.1$ for all flow matching models.
Following NR-SMC~\cite{lian2026test}, we apply seven steering steps.

As shown in \cref{tab:flow-models-geneval}, BTS achieves the highest ImageReward across all three flow matching models, demonstrating stronger reward alignment with deterministic samplers.
Compared with NR-SMC, BTS enables additional exploration of high-reward regions through barycentric movement, improving ImageReward by \textbf{3.46\%}, \textbf{5.76\%}, and \textbf{2.72\%} on SD3.5, FLUX.1, and FLUX.2, respectively.
Meanwhile, BTS creates new sampling branches, improving prompt adherence over the best-of-$N$ baseline, with the largest GenEval gain of \textbf{3.27\%} on FLUX.2 [klein].
Optimal transport and barycentric updates introduce little computational overhead.
BTS has comparable average runtime to NR-SMC on all three models.
\Cref{fig:flux-comparison} illustrates improvements in object relationships and image quality.

\subsection{Scaling with the Number of Particles}
\label{sec:particle-scaling}

\begin{table}[t]
    \centering
    \caption{Comparison with 8 and 16 particles on the GenEval dataset using SDXL. We highlight the \protect\colorbox{resultbest}{top} and \protect\colorbox{resultsecond}{second} highest results within each column.}
    \label{tab:sdxl-particle-count}
    \begingroup
    \footnotesize
    \setlength{\tabcolsep}{1.8pt}
    \renewcommand{\arraystretch}{1.05}
    \begin{tabular*}{\columnwidth}{@{\extracolsep{\fill}}l*{6}{c}@{}}
        \toprule
        & \multicolumn{3}{c}{$N=8$} & \multicolumn{3}{c}{$N=16$} \\
        \cmidrule(lr){2-4}\cmidrule(l){5-7}
        Method & ImageReward & GenEval & HPS & ImageReward & GenEval & HPS \\
        \midrule
        BoN   & 1.3787 & 0.6535 & 0.3119 & 1.4450 & 0.6745 & 0.3122 \\
        FKD   & 1.4191 & 0.6760 & 0.3122 & 1.4827 & 0.6695 & 0.3134 \\
        BFS   & 1.4518 & 0.6748 & 0.3126 & 1.5110 & 0.6764 & \cellcolor{resultbest}0.3136 \\
        VASR  & 1.4528 & 0.6753 & \cellcolor{resultbest}0.3128 & \cellcolor{resultsecond}1.5219 & \cellcolor{resultbest}0.6886 & \cellcolor{resultsecond}0.3135 \\
        DTS   & \cellcolor{resultbest}1.4561 & \cellcolor{resultsecond}0.6800 & \cellcolor{resultbest}0.3128 & 1.5055 & 0.6707 & \cellcolor{resultsecond}0.3135 \\
        C-DTS & \cellcolor{resultsecond}1.4530 & \cellcolor{resultbest}0.6817 & \cellcolor{resultsecond}0.3127 & \cellcolor{resultbest}1.5303 & \cellcolor{resultsecond}0.6858 & \cellcolor{resultbest}0.3136 \\
        \bottomrule
    \end{tabular*}
    \endgroup
\end{table}

We evaluate particle scaling on SDXL with 8 and 16 particles.
Since the number of particles affects reward marginals and constraints, we make minor parameter adjustments accordingly, as detailed in \cref{sec:implementation-details}.

\Cref{tab:sdxl-particle-count} shows that OT-steering achieves the highest ImageReward with both 8 and 16 particles.
With 8 particles, DTS improves ImageReward over FK-steering by \textbf{2.61\%}, while C-DTS achieves the highest GenEval score of 68.17\%.
With 16 particles, more particles can receive similar probabilities within each conditional distribution, amplifying Max selection bias.
Thus, DTS gains less from additional particles than the SOTA baselines BFS and VASR.
Through additional constraints, C-DTS makes more effective use of these particles, achieving the highest ImageReward and second-highest GenEval score with 16 particles.
HPS scores remain close on the relatively simple GenEval prompts, suggesting limited differentiation in perceptual quality.
In \cref{sec:additional-results}, we explore resampling-based DTS, which mitigates selection bias with more particles for more stable performance gains.

\subsection{Ablation Study}
\label{sec:ablation}

\begin{table}[t]
    \centering
    \caption{Ablation of geometric cost, transport mechanism, and constraints on the GenEval dataset using SDXL~\cite{podell2024sdxl} with four particles. We highlight the \protect\colorbox{resultbest}{top} and \protect\colorbox{resultsecond}{second} highest results.}
    \label{tab:geometry-mechanism-ablation}
    \begingroup
    \footnotesize
    \setlength{\tabcolsep}{2pt}
    \renewcommand{\arraystretch}{1.05}
    \begin{tabular*}{\columnwidth}{@{\extracolsep{\fill}}clccc@{}}
        \toprule
        Geometry & Mechanism & Constraints & ImageReward & GenEval \\
        \midrule
        \textcolor{red}{\ding{55}} & Resample & \textcolor{red}{\ding{55}} & 1.3009 & 0.6398 \\
        \textcolor{red}{\ding{55}} & Max & \textcolor{red}{\ding{55}} & 1.2901 & 0.6369 \\
        \textcolor{green!50!black}{\ding{51}} & Resample & \textcolor{red}{\ding{55}} & 1.3304 & 0.6489 \\
        \textcolor{green!50!black}{\ding{51}} & Max & \textcolor{red}{\ding{55}} & \cellcolor{resultsecond}1.3352 & \cellcolor{resultbest}0.6615 \\
        \textcolor{green!50!black}{\ding{51}} & Max & \textcolor{green!50!black}{\ding{51}} & \cellcolor{resultbest}1.3361 & \cellcolor{resultsecond}0.6598 \\
        \bottomrule
    \end{tabular*}
    \endgroup
\end{table}

\paragraph{Ablation of DTS.}
We ablate DTS on the GenEval dataset using SDXL with 4 particles.
We replace the cosine transport cost with a constant cost to construct OT-steering without geometry.
In \cref{tab:geometry-mechanism-ablation}, both Resample and Max improve reward alignment over best-of-$N$ without geometry, but Max yields a lower ImageReward than Resample.
Without geometric costs, the conditional distributions reduce to a shared sampling distribution, so Max concentrates all particles on the same highest-reward particle and restricts exploration.
Introducing geometry improves ImageReward by 2.27\% for Resample and 3.50\% for Max.
With geometry, Max exploits particle-specific transport preferences and eliminates resampling randomness, further improving reward alignment under limited particle budgets.

By introducing additional constraints, C-DTS further improves reward alignment over DTS with modest computational overhead.
With 4 or 8 particles, the two methods often select the same highest-reward particle, limiting the improvement.
With 16 particles, C-DTS mitigates selection bias and improves performance, demonstrating its practical potential.
See \cref{sec:additional-results} for experiments and analysis.

\paragraph{Ablation of BTS.}
\Cref{tab:bts-elite-ablation} presents BTS ablations on FLUX.1 and FLUX.2.
We use NR-SMC as a baseline with noise rejuvenation but no additional barycentric transport.
Without elite retention, BTS improves ImageReward over NR-SMC by \textbf{4.48\%} and \textbf{1.13\%}, and GenEval by \textbf{1.31\%} and \textbf{0.84\%} on the two models, respectively.
These gains show that barycentric exploration provides benefits beyond noise rejuvenation.
Retaining the best particle improves ImageReward by \textbf{1.23\%} and \textbf{1.57\%} over BTS without retention.
Elite retention further stabilizes reward alignment and complements exploration through barycentric transport.

\subsection{Hyperparameter Analysis}
\label{sec:hyperparameters}

We analyze the hyperparameters of OT-steering on SDXL. Further hyperparameter analysis is provided in \cref{sec:additional-results}.

\paragraph{Number of steering steps.}
\Cref{fig:sdxl-comparison} (right) shows that moderately increasing steering steps improves reward alignment, demonstrating that OT-steering effectively guides particles towards the reward target.
The slight performance drop with excessive steering is associated with overreliance on uncertain early-stage rewards.

\paragraph{Smoothing coefficient $\alpha$.}
$\alpha$ controls the smoothing of the reward-tilted target.
\Cref{tab:dts-parameter-cost-ablation} shows that reducing $\alpha$ further strengthens reward tilting.
However, excessive reward tilting lowers GenEval scores, indicating ``reward hacking''.
With strong smoothing ($\alpha=0.5$), geometric costs favor self-transport, and DTS matches best-of-$N$.

\begin{table}[t]
    \centering
    \caption{Ablation of elite retention in BTS on the GenEval dataset using FLUX.1 [dev]~\cite{flux2024} and FLUX.2 [klein]~\cite{flux-2-2025} with four particles. We highlight the \protect\colorbox{resultbest}{top} and \protect\colorbox{resultsecond}{second} highest results.}
    \label{tab:bts-elite-ablation}
    \begingroup
    \footnotesize
    \setlength{\tabcolsep}{2pt}
    \renewcommand{\arraystretch}{1.05}
    \begin{tabular*}{\columnwidth}{@{\extracolsep{\fill}}l*{4}{c}@{}}
        \toprule
        & \multicolumn{2}{c}{FLUX.1 [dev]~\cite{flux2024}} & \multicolumn{2}{c}{FLUX.2 [klein]~\cite{flux-2-2025}} \\
        \cmidrule(lr){2-3}\cmidrule(l){4-5}
        BTS & ImageReward & GenEval & ImageReward & GenEval \\
        \midrule
        Without elite retention & \cellcolor{resultsecond}1.4023 & \cellcolor{resultbest}0.7138 & \cellcolor{resultsecond}1.3926 & \cellcolor{resultsecond}0.8212 \\
        With elite retention & \cellcolor{resultbest}1.4195 & \cellcolor{resultsecond}0.7105 & \cellcolor{resultbest}1.4145 & \cellcolor{resultbest}0.8323 \\
        \midrule
        \textcolor{gray}{NR-SMC~\cite{lian2026test}} & \textcolor{gray}{1.3422} & \textcolor{gray}{0.7007} & \textcolor{gray}{1.3771} & \textcolor{gray}{0.8128} \\
        \bottomrule
    \end{tabular*}
    \endgroup
\end{table}

\begin{table}[t]
    \centering
    \caption{DTS hyperparameter analysis on SDXL~\cite{podell2024sdxl} with four particles on GenEval. Defaults are $\beta=1$, $\alpha=0.25$, and cosine cost. We highlight the \protect\colorbox{resultbest}{top} and \protect\colorbox{resultsecond}{second} highest results.}
    \label{tab:dts-parameter-cost-ablation}
    \begingroup
    \footnotesize
    \setlength{\tabcolsep}{2pt}
    \renewcommand{\arraystretch}{1.05}
    \begin{tabular*}{\columnwidth}{@{\extracolsep{\fill}}l*{7}{c}@{}}
        \toprule
        & (default) & \multicolumn{3}{c}{$\alpha$} & \multicolumn{2}{c}{$\beta$} & Cost \\
        \cmidrule(lr){3-5}\cmidrule(lr){6-7}\cmidrule(l){8-8}
        Metric & DTS & 0 & 0.1 & 0.5 & 5 & 10 & MSE \\
        \midrule
        ImageReward & 1.3352 & \cellcolor{resultsecond}1.3384 & \cellcolor{resultbest}1.3448 & 1.2783 & 1.3105 & 1.3010 & 1.3274 \\
        GenEval & \cellcolor{resultbest}0.6615 & 0.6463 & 0.6502 & 0.6410 & 0.6432 & 0.6390 & \cellcolor{resultsecond}0.6578 \\
        \bottomrule
    \end{tabular*}
    \endgroup
\end{table}

\paragraph{Reward coefficient $\beta$.}
$\beta$ controls how strongly the target concentrates on high-reward particles.
Increasing $\beta$ accentuates differences in unstable early-stage rewards, further amplifying Max selection bias and reducing performance.

\paragraph{Geometric cost.}
Using MSE as the geometric cost still improves ImageReward and GenEval over best-of-$N$.
This further validates the role of geometric cost and the stability of the OT-steering framework.

\section{Conclusion}
\label{sec:conclusion}
We established OT-steering, a unified framework for inference-time scaling and steering of diffusion models.
OT-steering jointly models particle rewards and geometry through a transport plan that induces particle-specific conditional distributions.
We further developed DTS and BTS to realize transport through particle selection and barycentric exploration, respectively, supporting stochastic and deterministic samplers within the same framework.
Experiments across four diffusion and flow matching models demonstrate improved reward alignment, image quality, and compositional generation with little additional computational cost.
These results highlight the value of particle geometry in inference-time steering of diffusion models.
\par
\section*{LLM Usage Statement}
We used OpenAI Codex with GPT-6 Astra to assist with this research. Based on our core research ideas, we implemented the code and developed an automated experimental pipeline with assistance from the tool. We also used the tool to assist with verifying, summarizing, and visualizing experimental results. During manuscript preparation, we used the tool for translation, language editing, and reviewer-style feedback on the full manuscript to improve its quality. We created the core methodological diagram without AI assistance. We selected and provided the related work and references; assistance from the tool in this area was limited to reference verification. We reviewed all AI-assisted outputs and take full responsibility for the final submission, including all AI-assisted text, claims, and experimental results.
\par
{\small\bibliographystyle{ieeenat_fullname}\bibliography{main}}

\clearpage
\backrefsetup{disable}
\activateappendixtheorems
\maketitlesupplementary

\appendix
\section{Implementation Details}
\label{sec:implementation-details}

\subsection{OT-steering Algorithm}
\label{sec:implementation-algorithm}
\Cref{alg:ot-steering} presents the overall sampling procedure. At each steering step, we evaluate rewards and geometric costs on predicted clean states, construct the reward-tilted marginal, and solve for the transport plan. The resulting conditional distributions are passed to a steering operator: DTS selects current noisy states, while BTS reconstructs noisy states from clean barycenters. All particle updates use the same pre-steering states and are applied simultaneously before the next sampler step.

\paragraph{Discrete Transport Steering.}
\Cref{alg:dts} implements the two DTS realizations in \cref{sec:dta}. Resample independently draws a target index from each row of $Q$, while Max selects its largest-probability target. Both copy the selected particle's current noisy state. Ties in Max are resolved by a fixed index order.

\begin{algorithm}[t]
\caption{Discrete Transport Steering (DTS)}
\label{alg:dts}
\small
\begin{algorithmic}[1]
\Require Current states $\{x_t^i\}_{i=1}^{N}$, conditional matrix $Q$, mode $\in\{\mathrm{Resample},\mathrm{Max}\}$
\Ensure Updated states $\{x_t^{i,\mathrm{new}}\}_{i=1}^{N}$
\For{$i=1,\ldots,N$}
    \If{mode $=\mathrm{Resample}$}
        \State Sample $I_i\sim\operatorname{Categorical}(Q_{i:})$
    \Else
        \State $I_i\gets\arg\max_jQ_{ij}$
    \EndIf
\EndFor
\State $x_t^{i,\mathrm{new}}\gets x_t^{I_i}$ for all $i$
\State \Return $\{x_t^{i,\mathrm{new}}\}_{i=1}^{N}$
\end{algorithmic}
\end{algorithm}

\paragraph{Constrained Discrete Transport Steering.}
\Cref{alg:cdts} enforces the capacity $U$ and coverage $M$ in \cref{eq:dts-feasible-draft}. Max solves a binary assignment problem; Resample independently draws an index from each row of $Q$ and rejects infeasible selections, with at most $T$ attempts. Solver failure or exhausted attempts raises an error.

\begin{algorithm}[t]
\caption{Constrained DTS (C-DTS)}
\label{alg:cdts}
\small
\begin{algorithmic}[1]
\Require States $X=\{x_t^i\}_{i=1}^N$, conditional matrix $Q$, mode, capacity $U$, coverage $M$, attempt limit $T$
\Ensure Updated states $\{x_t^{i,\mathrm{new}}\}_{i=1}^{N}$
\State Verify $Q_{ij}>0$ and $\sum_jQ_{ij}=1$
\If{mode $=\mathrm{Max}$}
    \State $S_{ij}\gets\log Q_{ij}$
    \State Solve $\max_{z,y}\sum_{i,j}z_{ij}S_{ij}$ subject to
    \Statex \hspace{\algorithmicindent}\hspace{\algorithmicindent}$\sum_jz_{ij}=1,\quad y_j\le\sum_i z_{ij}\le U y_j,$
    \Statex \hspace{\algorithmicindent}\hspace{\algorithmicindent}$\sum_jy_j\ge M,\quad z_{ij},y_j\in\{0,1\}$
    \State Raise an error if the solver fails
    \State $I_i\gets$ the unique $j$ with $z_{ij}=1$ for all $i$
\Else
    \For{$a=1,\ldots,T$}
        \State Sample $I_i\sim\operatorname{Categorical}(Q_{i:})$ for all $i$
        \If{$\mathbf I\in\mathcal F_{U,M}$} \State \textbf{break} \EndIf
    \EndFor
\EndIf
\State Raise an error if $\mathbf I\notin\mathcal F_{U,M}$
\State $x_t^{i,\mathrm{new}}\gets x_t^{I_i}$ for all $i$
\State \Return $\{x_t^{i,\mathrm{new}}\}_{i=1}^{N}$
\end{algorithmic}
\end{algorithm}

\paragraph{Barycentric Transport Steering.}
\Cref{alg:bts} implements BTS for the flow-matching interpolation in \cref{eq:prelim-flow-interpolation}. We retain the highest-reward particle's current state. For each remaining particle, we compute a barycenter of the predicted clean states using $Q_{i:}$, then reconstruct its state at time $t$ with independent Gaussian noise. Ties in elite selection are resolved by a fixed index order.

\begin{algorithm}[t]
\caption{Barycentric Transport Steering (BTS)}
\label{alg:bts}
\small
\begin{algorithmic}[1]
\Require Current states $\{x_t^i\}_{i=1}^{N}$, clean predictions $\{\hat x_{0\mid t}^i\}_{i=1}^{N}$, rewards $\{r_i\}_{i=1}^{N}$, conditional matrix $Q$, time $t$
\Ensure Updated states $\{x_t^{i,\mathrm{new}}\}_{i=1}^{N}$
\State $i^\star\gets\arg\max_i r_i$
\State $x_t^{i^\star,\mathrm{new}}\gets x_t^{i^\star}$
\For{each $i\ne i^\star$}
    \State $\bar x_{0\mid t}^i\gets\sum_j Q_{ij}\hat x_{0\mid t}^j$
    \State Sample $\xi_i\sim\mathcal N(0,I)$
    \State $x_t^{i,\mathrm{new}}\gets(1-t)\bar x_{0\mid t}^i+t\xi_i$
\EndFor
\State \Return $\{x_t^{i,\mathrm{new}}\}_{i=1}^{N}$
\end{algorithmic}
\end{algorithm}

\subsection{Baseline Reproduction}
\label{sec:baseline-reproduction}
\begin{itemize}
    \item \textbf{Best-of-$N$ (BoN).} For each prompt, we independently generate $N$ candidate images using the backbone model's sampler and select the image with the highest ImageReward score. All candidates follow the original sampling process without intermediate steering. We use the same particle count and backbone sampling settings as the corresponding steering methods.
    \item \textbf{Feynman--Kac Steering (FKD), ICML 2025}~\cite{singhal2025general}. FKD uses Feynman--Kac interacting particle systems to steer diffusion models toward reward-tilted target distributions through potential-based reweighting and particle resampling. We reproduce FKD using its official public implementation, following the original recommendations with $\lambda=10$, the MAX potential, and its adaptive resampling gate. We use FKD as our primary framework-level baseline. For fair comparison, all steering baselines and our methods follow its intermediate reward evaluation using ImageReward on decoded clean predictions and its five-step steering schedule in experiments with stochastic samplers. The intervention indices are specified in \Cref{tab:sdxl-parameter-details,tab:particle-parameter-details}.
    \item \textbf{Breadth-First Search (BFS), ICLR 2026}~\cite{zhang2026inference}. BFS formulates diffusion sampling as a fixed-width tree search, allocating offspring to candidate trajectories according to intermediate rewards. We reproduce the BFS variant used in the paper's text-to-image experiments using its official public implementation. It combines a MAX potential with increasing reward tempering and uses the Srinivasan Sampling Process (SSP), a low-variance randomized resampling scheme, to allocate a fixed number of offspring according to reward weights. Subsequent stochastic diffusion transitions allow replicated trajectories to diverge and continue exploration. We retain the official settings of $\lambda=10$ and increasing tempering.
    \item \textbf{Variance-Aware Systematic Resampling (VASR), NeurIPS 2026}~\cite{shekhar2026vasr}. VASR, introduced as Fleming--Viot Diffusion (FVD) in an earlier version, combines variance-aware mass allocation with systematic resampling to control particle offspring variance. Following the paper's text-to-image experiments, we adopt VASR-MAX, which redirects additional copies produced by systematic resampling to the highest-reward particle. As no official implementation was available at the time of reproduction, we implement the method based on the original paper within the FK-steering codebase. We follow the recommended settings with $\lambda=1$ and z-score normalization of reward values.
    \item \textbf{Noise-Rejuvenated Sequential Monte Carlo (NR-SMC), TMLR 2026}~\cite{lian2026test}. NR-SMC adapts reward-guided SMC to flow matching models through noise rejuvenation and look-ahead refinement. Noise rejuvenation combines fresh Gaussian noise with the predicted endpoint to create alternative trajectories after resampling, while look-ahead refinement uses an additional flow-matching step to improve reward estimation before weighting. We reproduce NR-SMC using its official public implementation and retain the parameter settings provided in the code. We use NR-SMC as our primary baseline for deterministic samplers and adopt its sampling settings and steering schedule for fair comparison. Our noise rejuvenation also follows the same construction.
\end{itemize}

\subsection{Parameter Details}
\label{sec:parameter-details}

\begin{table*}[t]
    \centering
    \caption{SDXL and FLUX.1 [dev] parameter settings for \Cref{tab:sdxl-main}. Steering indices are zero-based. Guidance scale denotes CFG for SDXL and distilled guidance for FLUX.1 [dev].}
    \label{tab:sdxl-parameter-details}
    \begingroup
    \small
    \setlength{\tabcolsep}{2pt}
    \renewcommand{\arraystretch}{1.15}
    \begin{tabular*}{\textwidth}{@{\extracolsep{\fill}}ll|cccc@{}}
        \toprule
        \multirow{3}{*}{Category} & \multirow{3}{*}{Parameter} & \multicolumn{4}{c}{\Cref{tab:sdxl-main}} \\
        \cmidrule(lr){3-6}
        & & \multicolumn{2}{c}{SDXL} & \multicolumn{2}{c}{FLUX.1 [dev]} \\
        \cmidrule(lr){3-4}\cmidrule(lr){5-6}
        & & GenEval & ImageReward & GenEval & ImageReward \\
        \midrule
        \multirow{5}{*}{\shortstack[l]{General\\parameters}}
        & Particles $N$ & 4 & 4 & 4 & 4 \\
        & Image resolution & $1024\times1024$ & $1024\times1024$ & $1024\times1024$ & $1024\times1024$ \\
        & Guidance scale & 7.5 & 7.5 & 3.5 & 3.5 \\
        & Sampling steps & 100 & 100 & 50 & 50 \\
        & Steering indices $\mathcal S$ & $\{20,40,60,80,99\}$ & $\{20,40,60,80,99\}$ & $\{10,20,30,40,49\}$ & $\{10,20,30,40,49\}$ \\
        \midrule
        \multirow{3}{*}{\shortstack[l]{Optimal transport\\parameters}}
        & Cost & Cosine & Cosine & Cosine & Cosine \\
        & Regularization $\varepsilon$ & 0.2 & 0.2 & 0.2 & 0.2 \\
        & Sinkhorn iterations & 100 & 100 & 100 & 100 \\
        \midrule
        \multirow{4}{*}{\shortstack[l]{Reward-tilted\\marginal\\parameters}}
        & Reward model & ImageReward & ImageReward & ImageReward & ImageReward \\
        & Normalization & Z-score & Z-score & Z-score & Z-score \\
        & Reward sensitivity $\beta$ & 1 & 1 & 1 & 1 \\
        & Smoothing coefficient $\alpha$ & 0.25 & 0.1 & 0.1 & 0.1 \\
        \midrule
        Steering mechanism & Discrete steering & Max & Max & Max & Max \\
        \midrule
        \multirow{2}{*}{\shortstack[l]{Constraints\\(C-DTS)}}
        & Capacity $U$ & 3 & 3 & 3 & 3 \\
        & Coverage $M$ & / & / & / & / \\
        \bottomrule
    \end{tabular*}
    \endgroup
\end{table*}

\afterpage{%
\begin{table*}[t]
\centering
\begin{minipage}[t]{\columnwidth}
    \centering
    \caption{SDXL parameter settings for \Cref{tab:sdxl-particle-count} on GenEval. Steering indices are zero-based.}
    \label{tab:particle-parameter-details}
    \begingroup
    \small
    \setlength{\tabcolsep}{2pt}
    \renewcommand{\arraystretch}{1.15}
    \begin{tabular*}{\columnwidth}{@{\extracolsep{\fill}}ll|*{2}{>{\centering\arraybackslash}p{0.15\columnwidth}}@{}}
        \toprule
        Category & Parameter & \multicolumn{2}{c}{\Cref{tab:sdxl-particle-count}} \\
        \midrule
        \multirow{5}{*}{\shortstack[l]{General\\parameters}}
        & Particles $N$ & 8 & 16 \\
        & Image resolution & \multicolumn{2}{c}{$1024\times1024$} \\
        & CFG scale & \multicolumn{2}{c}{7.5} \\
        & Sampling steps & \multicolumn{2}{c}{100} \\
        & Steering indices $\mathcal S$ & \multicolumn{2}{c}{$\{20,40,60,80,99\}$} \\
        \midrule
        \multirow{3}{*}{\shortstack[l]{Optimal\\transport\\parameters}}
        & Cost & \multicolumn{2}{c}{Cosine} \\
        & Regularization $\varepsilon$ & \multicolumn{2}{c}{0.2} \\
        & Sinkhorn iterations & \multicolumn{2}{c}{100} \\
        \midrule
        \multirow{4}{*}{\shortstack[l]{Reward-tilted\\marginal\\parameters}}
        & Reward model & \multicolumn{2}{c}{ImageReward} \\
        & Normalization & \multicolumn{2}{c}{Z-score} \\
        & Reward sensitivity $\beta$ & 1 & 5 \\
        & Smoothing coefficient $\alpha$ & \multicolumn{2}{c}{0.1} \\
        \midrule
        \shortstack[l]{Steering\\mechanism} & Discrete steering & \multicolumn{2}{c}{Max} \\
        \midrule
        \multirow{2}{*}{\shortstack[l]{Constraints\\(C-DTS)}}
        & Capacity $U$ & 6 & 12 \\
        & Coverage $M$ & \multicolumn{2}{c}{4} \\
        \bottomrule
    \end{tabular*}
    \endgroup
\end{minipage}%
\hfill
\begin{minipage}[t]{\columnwidth}
    \centering
    \caption{Parameter settings for SD3.5 Medium, FLUX.1 [dev], and FLUX.2 [klein] in \Cref{tab:flow-models-geneval}.}
    \label{tab:bts-parameter-details}
    \begingroup
    \small
    \setlength{\tabcolsep}{1.5pt}
    \renewcommand{\arraystretch}{1.15}
    \begin{tabular*}{\columnwidth}{@{\extracolsep{\fill}}ll|c@{}}
        \toprule
        Category & Parameter & \Cref{tab:flow-models-geneval} \\
        \midrule
        \multirow{5}{*}{\shortstack[l]{General\\parameters}}
        & Particles $N$ & 4 \\
        & Image resolution & $1024\times1024$ \\
        & Guidance scale & 3.5 \\
        & Sampling steps & 50 \\
        & Steering indices $\mathcal S$ & $\{5,10,15,20,25,30,35\}$ \\
        \midrule
        \multirow{3}{*}{\shortstack[l]{Optimal\\transport\\parameters}}
        & Cost & Cosine \\
        & Regularization $\varepsilon$ & 0.2 \\
        & Sinkhorn iterations & 100 \\
        \midrule
        \multirow{4}{*}{\shortstack[l]{Reward-tilted\\marginal\\parameters}}
        & Reward model & ImageReward \\
        & Normalization & Z-score \\
        & Reward sensitivity $\beta$ & 1.0 \\
        & Smoothing coefficient $\alpha$ & 0.1 \\
        \midrule
        \shortstack[l]{Steering\\mechanism} & Barycentric steering & BTS \\
        \bottomrule
    \end{tabular*}
    \endgroup
\end{minipage}
\end{table*}
}

Due to space constraints in the main paper, we provide detailed experimental parameter settings in this section. We organize the parameters into five categories. \textbf{General parameters} specify the backbone diffusion model's sampling configuration and are held fixed across methods within each comparison. \textbf{Optimal transport parameters} govern the computation of the transport plan. \textbf{Reward-tilted marginal parameters} control the reward marginal defined in \Cref{sec:steering-ot}. \textbf{Steering mechanism} specifies the realization introduced in \Cref{sec:dta,sec:bta}. \textbf{Constraints} specify the maximum number of copies per parent particle $U$ and the minimum number of distinct parents retained $M$ in C-DTS.

\paragraph{SDXL.}
We compare our methods with the baselines on SDXL using the same diffusion model parameters across methods. With 4 particles, we observe reward hacking on GenEval, potentially because ImageReward favors visual appeal over compositional correctness. We therefore use stronger uniform smoothing with $\alpha=0.25$ on GenEval, while setting $\alpha=0.1$ for the ImageReward dataset and particle-scaling experiments. For C-DTS, we use only the capacity constraint with 4 particles. Across all particle counts, we fix the maximum copies per parent to $U=3N/4$. With 8 and 16 particles, we additionally activate the coverage constraint with $M=4$. With 16 particles, weaker reward-based differentiation can make self-transport dominant, so we increase $\beta$ to 5 to strengthen reward-driven redistribution. Detailed parameter settings are provided in \Cref{tab:sdxl-parameter-details,tab:particle-parameter-details}.

\paragraph{FLUX.1 [dev] with a linear SDE sampler.}
Following Kim et al.~\cite{kim2026inference}, we adopt a linear SDE sampler for FLUX.1 [dev] to provide stochastic exploration for our steering methods. For $t\in[0,1]$, we consider the linear interpolation path
\begin{equation}
x_t=(1-t)x_0+t\epsilon,\qquad \epsilon\sim\mathcal N(0,I).
\label{eq:appendix-flux-linear-path}
\end{equation}
Using the score derived from the predicted velocity, we convert the flow ODE into a reverse-time SDE. We set the noise coefficient to
\[
g(t)=3t^2
\]
and use Euler--Maruyama integration with the scheduler's noise scale as time. Independent noise allows replicated particles to diverge after resampling, while its decreasing strength reduces perturbations toward the end of generation. Since flow matching models provide more stable clean-state estimates $\hat{x}_{0\mid t}$, we use a uniform smoothing coefficient of $\alpha=0.1$ across these models. Detailed parameter settings are provided in \Cref{tab:sdxl-parameter-details}.

\paragraph{Flow matching models with deterministic samplers.}
For deterministic samplers, we use the official Euler solver for SD3.5 Medium, FLUX.1 [dev], and FLUX.2 [klein], with uniform parameter settings across models, as detailed in \Cref{tab:bts-parameter-details}.

\section{Theoretical Analysis and Proofs}
\label{sec:transport-proofs}

\subsection{Background}
\label{sec:theory-background}

We fix a steering step $t$, the prompt $c$, and the current particle population, and follow the notation in \cref{sec:steering-ot}. To explain the construction of the reward-tilted target, we consider maximizing expected reward while controlling redistribution relative to the source. We introduce the Kullback--Leibler (KL) divergence.

\begin{appendixdefinition}[Kullback--Leibler divergence]
\label{def:background-kl}
For probability measures $P$ and $Q$, the Kullback--Leibler divergence is
\begin{equation}
\mathrm{KL}(P\Vert Q)
=\int\log\!\left(\frac{\mathrm dP}{\mathrm dQ}\right)\,\mathrm dP
\end{equation}
when $P$ is absolutely continuous with respect to $Q$, and $+\infty$ otherwise.
\end{appendixdefinition}

The following lemma shows that exponential reward tilting arises as the unique solution to KL-regularized reward maximization.

\begin{backgroundlemma}[Reward-tilted distribution]
\label[lemma]{lem:exponential-reward-tilting}
Let $\mu=\sum_{j=1}^{N}a_j\delta_{x_j}$ be a source distribution with $a_j>0$, and let $\tilde r_j$ denote the finite reward at $x_j$. For $\beta>0$, consider maximizing expected reward with KL regularization:
\begin{equation}
\max_{\nu\ll\mu}
\left\{\mathbb E_\nu[\tilde r]
-\frac{1}{\beta}\mathrm{KL}(\nu\Vert\mu)\right\}.
\label{eq:background-reward-optimization}
\end{equation}
The optimization is over probability distributions $\nu$ supported on the source particles. The unique optimal target distribution is $\nu^\star=\sum_jb_j^\star\delta_{x_j}$, where
\begin{equation}
b_j^\star=\frac{a_j\exp(\beta\tilde r_j)}
{\sum_{\ell=1}^{N}a_\ell\exp(\beta\tilde r_\ell)}.
\label{eq:background-exponential-tilting}
\end{equation}
\end{backgroundlemma}

\begin{proof}
Writing $\nu=\sum_jb_j\delta_{x_j}$, we expand the objective as
\begin{equation}
\sum_jb_j\tilde r_j-\frac{1}{\beta}\sum_jb_j\log\frac{b_j}{a_j},
\qquad b_j\ge0,\quad\sum_jb_j=1.
\end{equation}
Introduce a Lagrange multiplier $\lambda$ for the normalization constraint:
\begin{equation}
\mathcal L(b,\lambda)
=\sum_jb_j\left(\tilde r_j-\frac1\beta\log\frac{b_j}{a_j}-\lambda\right)+\lambda.
\end{equation}
For $b_j>0$, setting the derivative with respect to $b_j$ to zero gives
\begin{equation}
\frac{\partial\mathcal L}{\partial b_j}
=\tilde r_j-\frac{1}{\beta}\left(\log\frac{b_j}{a_j}+1\right)-\lambda=0.
\end{equation}
Rearranging yields
\begin{equation}
b_j=a_j\exp(\beta\tilde r_j)\exp(-1-\beta\lambda).
\label{eq:tilting-unnormalized-weights}
\end{equation}
The factor $\exp(-1-\beta\lambda)$ is shared by all particles. The constraint $\sum_jb_j=1$ therefore determines it as
\begin{equation}
\exp(-1-\beta\lambda)
=\left[\sum_\ell a_\ell\exp(\beta\tilde r_\ell)\right]^{-1},
\label{eq:tilting-normalization-factor}
\end{equation}
Substituting \cref{eq:tilting-normalization-factor} into \cref{eq:tilting-unnormalized-weights} gives the target masses in \cref{eq:background-exponential-tilting}. This solution is strictly positive and satisfies the stationarity and normalization conditions. Since the objective is strictly concave on the probability simplex, it is the unique global maximizer.
\end{proof}

This result motivates the exponential reward weighting in \cref{eq:smoothed-source-marginal}. The reward term favors higher-reward particles, while KL regularization controls deviation from the source distribution. Increasing $\beta$ reduces the regularization strength and increases the relative weighting of higher-reward particles.

The target distribution describes the intended reward allocation, whereas DTS and BTS realize transport through particle selection and barycentric updates. To measure the discrepancy between the realized distribution and the target while accounting for distances between their support points, we use the Wasserstein distance.

\begin{appendixdefinition}[Wasserstein distance]
\label[definition]{def:background-wasserstein}
Let $(\mathcal X,\rho)$ be a metric space, where $\rho(x,y)$ denotes the distance between $x$ and $y$. For probability measures $P$ and $Q$ with finite second moments, the second-order Wasserstein distance is
\begin{equation}
W_2(P,Q)=\left[\inf_{\gamma\in\Pi(P,Q)}
\int_{\mathcal X\times\mathcal X}\rho(x,y)^2\,\mathrm d\gamma(x,y)\right]^{1/2},
\end{equation}
where $\Pi(P,Q)$ denotes the set of couplings with marginals $P$ and $Q$.
\end{appendixdefinition}

Unless otherwise specified, we use $W=W_2$ in our theoretical analysis.

\subsection{Reward Gain}
\label{sec:proof-reward-new}

\begin{restatedpropositionone}[Reward gain through transport]
For $\beta>0$ and $\alpha\in[0,1]$, exact transport from the source $\mu_t$ to the smoothed reward-tilted target $\nu_t^\alpha=(1-\alpha)\nu_t+\alpha\mu_t$ yields the following reward gain:
\begin{equation}
 \Delta_R=\frac{1-\alpha}{\beta}[\mathrm{KL}(\nu_t\Vert\mu_t)+\mathrm{KL}(\mu_t\Vert\nu_t)]\ge0,
 \tag{17}
\end{equation}
where $\Delta_R=\mathbb E_{\nu_t^\alpha}[\tilde r]-\mathbb E_{\mu_t}[\tilde r]$, and $\mathrm{KL}(\cdot\Vert\cdot)$ denotes the Kullback--Leibler divergence.
\end{restatedpropositionone}

\begin{proof}
Following \cref{lem:exponential-reward-tilting}, we set the reward-tilted distribution to
\begin{equation}
\nu_t=\sum_jb_j\delta_{\hat{x}_{0\mid t}^{j}},
\qquad b_j=\frac{a_j e^{\beta\tilde r_j}}{\sum_\ell a_\ell e^{\beta\tilde r_\ell}}.
\label{eq:prop1-target-weights}
\end{equation}
Expanding the reward gain $\Delta_R$ and substituting $b_j^\alpha=(1-\alpha)b_j+\alpha a_j$, we obtain
\begin{equation}
\begin{aligned}
\Delta_R
&=\mathbb E_{\nu_t^\alpha}[\tilde r]-\mathbb E_{\mu_t}[\tilde r]\\
&=\sum_jb_j^\alpha\tilde r_j-\sum_ja_j\tilde r_j\\
&=\sum_j\bigl[(1-\alpha)b_j+\alpha a_j-a_j\bigr]\tilde r_j\\
&=(1-\alpha)\sum_j(b_j-a_j)\tilde r_j\\
&=\frac{1-\alpha}{\beta}\sum_j(b_j-a_j)(\beta\tilde r_j).
\end{aligned}
\label{eq:reward-gain-expanded}
\end{equation}
To rewrite the reward term, we divide the target-weight expression in \cref{eq:prop1-target-weights} by $a_j>0$:
\begin{equation}
\frac{b_j}{a_j}=\frac{e^{\beta\tilde r_j}}{\sum_\ell a_\ell e^{\beta\tilde r_\ell}}.
\end{equation}
Taking logarithms gives
\begin{equation}
\log\frac{b_j}{a_j}=\beta\tilde r_j
-\log\!\left(\sum_\ell a_\ell e^{\beta\tilde r_\ell}\right).
\label{eq:tilting-log-ratio}
\end{equation}
Substituting \cref{eq:tilting-log-ratio} into \cref{eq:reward-gain-expanded} and separating the two terms yields
\begin{equation}
\begin{aligned}
\Delta_R
&=\frac{1-\alpha}{\beta}\sum_j(b_j-a_j)\log\frac{b_j}{a_j}\\
&\quad+\frac{1-\alpha}{\beta}\log\!\left(\sum_\ell a_\ell e^{\beta\tilde r_\ell}\right)
\sum_j(b_j-a_j)\\
&=\frac{1-\alpha}{\beta}\sum_j(b_j-a_j)\log\frac{b_j}{a_j}.
\end{aligned}
\label{eq:reward-gain-log-sum}
\end{equation}
The normalization term is independent of $j$ and multiplies $\sum_j(b_j-a_j)=1-1=0$. In contrast, $\log(b_j/a_j)$ depends on $j$ and remains inside the weighted sum.

Splitting the sum in \cref{eq:reward-gain-log-sum} and using $-\log(b_j/a_j)=\log(a_j/b_j)$, we obtain
\begin{equation}
\begin{aligned}
\Delta_R
&=\frac{1-\alpha}{\beta}\left[\sum_jb_j\log\frac{b_j}{a_j}
-\sum_ja_j\log\frac{b_j}{a_j}\right]\\
&=\frac{1-\alpha}{\beta}\left[\sum_jb_j\log\frac{b_j}{a_j}
+\sum_ja_j\log\frac{a_j}{b_j}\right]\\
&=\frac{1-\alpha}{\beta}\bigl[\mathrm{KL}(\nu_t\Vert\mu_t)
+\mathrm{KL}(\mu_t\Vert\nu_t)\bigr]\ge0.
\end{aligned}
\end{equation}
The last step follows from the definition and nonnegativity of KL divergence, together with $\beta>0$ and $\alpha\in[0,1]$. Exact transport realizes $\nu_t^\alpha$, so $\Delta_R$ is the expected reward gain after transport.
\end{proof}

\paragraph{Discussion.}
Proposition~\ref{prop:reward-new} formalizes our view of reward-guided steering as transport from the current particle distribution to a reward-tilted target. Under this view, the expected reward gain admits an exact expression in terms of the KL divergences between the source and target distributions, providing a common reference for analyzing different steering mechanisms. Since this gain depends only on the source and target distributions, geometric costs can control transport pairings while preserving the gain under exact transport. These properties support the separation of reward allocation and geometric control in our framework; Proposition~\ref{prop:unified-new} further accounts for errors introduced by steering realization.

\subsection{Geometric Control}
\label{sec:proof-geometry-new}

\begin{restatedpropositiontwo}[Geometric control]
Let $Q$ denote the conditional distributions induced by the entropic optimal transport plan with regularization $\varepsilon>0$. For source particles $i,k$ and target particles $j,\ell$, the two transport pairings $(i\to j,k\to\ell)$ and $(i\to\ell,k\to j)$ satisfy
\begin{equation}
\frac{Q_{ij}Q_{k\ell}}{Q_{i\ell}Q_{kj}}
=\exp\!\left(\frac{C_{i\ell}+C_{kj}-C_{ij}-C_{k\ell}}{\varepsilon}\right).
\tag{18}
\end{equation}
For symmetric costs with zero diagonal, self-transport $(i\to i,k\to k)$ and reciprocal transport $(i\to k,k\to i)$ satisfy
\begin{equation}
\frac{Q_{ii}Q_{kk}}{Q_{ik}Q_{ki}}
=\exp\!\left(\frac{2C_{ik}}{\varepsilon}\right).
\tag{19}
\end{equation}
\end{restatedpropositiontwo}

\begin{proof}
To prove the proposition, we first introduce the following lemma.

\begin{backgroundlemma}[Scaling form of entropic optimal transport~\cite{cuturi2013sinkhorn}]
\label[lemma]{lem:entropic-scaling}
Let $a$ and $b^\alpha$ be strictly positive probability vectors, $C$ a finite cost matrix, and $\varepsilon>0$. The unique solution to
\begin{equation}
\min_{\pi\in\Pi(a,b^\alpha)}\langle\pi,C\rangle-\varepsilon H(\pi)
\end{equation}
has the form
\begin{equation}
\pi_{ij}^{\star}=u_i\exp\!\left(-\frac{C_{ij}}{\varepsilon}\right)v_j,
\label{eq:appendix-sinkhorn-scaling}
\end{equation}
where $u_i>0$ and $v_j>0$ are scaling factors chosen to satisfy the marginal constraints
\begin{equation}
\sum_j\pi_{ij}^{\star}=a_i,
\qquad\sum_i\pi_{ij}^{\star}=b_j^\alpha.
\end{equation}
\end{backgroundlemma}
By \cref{lem:entropic-scaling} and the definition $Q_{ij}=\pi_{t,ij}^{\star}/a_i$, the conditional transport probabilities satisfy
\begin{equation}
Q_{ij}=\frac{u_i}{a_i}\exp\!\left(-\frac{C_{ij}}{\varepsilon}\right)v_j.
\end{equation}
Under conditionally independent selection, the products of conditional probabilities represent the joint probabilities of the two transport pairings. For the pairings $(i\to j,k\to\ell)$ and $(i\to\ell,k\to j)$, these products are
\begin{equation}
\begin{aligned}
Q_{ij}Q_{k\ell}
&=\frac{u_i u_k v_j v_\ell}{a_i a_k}
\exp\!\left(-\frac{C_{ij}+C_{k\ell}}{\varepsilon}\right),\\
Q_{i\ell}Q_{kj}
&=\frac{u_i u_k v_\ell v_j}{a_i a_k}
\exp\!\left(-\frac{C_{i\ell}+C_{kj}}{\varepsilon}\right).
\end{aligned}
\label{eq:pairing-probability-products}
\end{equation}
Both pairings in \cref{eq:pairing-probability-products} involve the same source and target particles, so the factors $u_i u_k v_j v_\ell/(a_i a_k)$ are identical. Taking the ratio of these two products gives
\begin{equation}
\begin{aligned}
\frac{Q_{ij}Q_{k\ell}}{Q_{i\ell}Q_{kj}}
&=\frac{\exp\!\left[-(C_{ij}+C_{k\ell})/\varepsilon\right]}
{\exp\!\left[-(C_{i\ell}+C_{kj})/\varepsilon\right]}\\
&=\exp\!\left(\frac{C_{i\ell}+C_{kj}-C_{ij}-C_{k\ell}}{\varepsilon}\right).
\end{aligned}
\end{equation}
This proves \cref{eq:geometry-selectivity-new}. Under conditionally independent selection, the pairing with lower total geometric cost is exponentially more likely, with the probability ratio determined by the cost difference divided by $\varepsilon$.
In particular, consider self-transport under symmetric costs with zero diagonal. Setting $j=i$ and $\ell=k$ in \cref{eq:geometry-selectivity-new} gives
\begin{equation}
\frac{Q_{ii}Q_{kk}}{Q_{ik}Q_{ki}}
=\exp\!\left(\frac{C_{ik}+C_{ki}-C_{ii}-C_{kk}}{\varepsilon}\right).
\end{equation}
Since $C_{ik}=C_{ki}$ and $C_{ii}=C_{kk}=0$, we obtain
\begin{equation}
\frac{Q_{ii}Q_{kk}}{Q_{ik}Q_{ki}}
=\exp\!\left(\frac{2C_{ik}}{\varepsilon}\right),
\end{equation}
which proves \cref{eq:geometry-reciprocal-new}. Under conditionally independent selection, the relative preference for self-transport over reciprocal transport increases exponentially with the geometric cost between the two particles.
\end{proof}

\paragraph{Discussion.}
Geometric costs reshape the relative probabilities of particle transport pairings. \Cref{eq:geometry-selectivity-new} shows that pairings with lower total geometric cost receive exponentially larger products of conditional transport probabilities. This favors transport between geometrically nearby particles, consistent with our design intuition that higher-reward particles should preferentially take over nearby lower-reward particles. For self-transport, \cref{eq:geometry-reciprocal-new} shows that retaining two particles is increasingly favored over exchanging them as their geometric separation grows. This preference may help retain rare particles in underexplored regions, allowing their trajectories to continue until their potential is better reflected by subsequent rewards.

Optimal transport introduces these geometric preferences while preserving the prescribed reward allocation. Directly combining reward and geometric cost into source-specific scores and normalizing each row generally changes the aggregate target marginal. In contrast, OT-steering specifies the reward-tilted marginal first and optimizes the coupling subject to this constraint. Proposition~\ref{prop:reward-new} then characterizes the reward gain determined by the marginal, while Proposition~\ref{prop:geometry-new} characterizes the geometric preferences within the coupling. This separation allows geometry to organize particle interactions without altering the expected reward gain under exact transport.

These preferences also affect finite-particle steering. Without geometry, a constant cost yields $Q_{ij}=b_j^\alpha$, so all source particles share the same selection distribution. Under Max, a unique maximizer therefore directs every source particle to the same target. Geometric costs make the conditional preferences source-dependent, allowing different particles to select different targets and helping avoid premature concentration on a single particle. Under Resample, geometry replaces repeated sampling from a shared reward distribution with source-specific choices that account for geometric proximity, while preserving the target marginal in expectation. The ablations in \cref{tab:geometry-mechanism-ablation} support the benefit of this design, showing improved reward alignment for both Resample and Max when geometry is introduced.

\subsection{Error Analysis}
\label{sec:proof-unified-new}

\begin{restatedpropositionthree}[Steering realization error]
Let $\widehat\nu_t$ be the realized particle distribution. If the standardized reward $\tilde r$ is $L$-Lipschitz, then
\begin{equation}
\mathbb E_{\widehat\nu_t}[\tilde r]-\mathbb E_{\mu_t}[\tilde r]
\ge\Delta_R-LW(\widehat\nu_t,\nu_t^\alpha).
\tag{20}
\end{equation}
where $W$ denotes the Wasserstein distance.
\end{restatedpropositionthree}

\begin{proof}
The realized reward gain can be written as
\begin{equation}
\begin{aligned}
&\mathbb E_{\widehat\nu_t}[\tilde r]-\mathbb E_{\mu_t}[\tilde r]\\
&=\bigl(\mathbb E_{\nu_t^\alpha}[\tilde r]-\mathbb E_{\mu_t}[\tilde r]\bigr)
+\bigl(\mathbb E_{\widehat\nu_t}[\tilde r]-\mathbb E_{\nu_t^\alpha}[\tilde r]\bigr)\\
&=\Delta_R+\mathbb E_{\widehat\nu_t}[\tilde r]-\mathbb E_{\nu_t^\alpha}[\tilde r].
\end{aligned}
\label{eq:realized-gain-decomposition}
\end{equation}
It therefore suffices to bound the expected reward difference between the realized and target distributions. For any coupling $\gamma\in\Pi(\widehat\nu_t,\nu_t^\alpha)$, its marginals give
\begin{equation}
\mathbb E_{\widehat\nu_t}[\tilde r]-\mathbb E_{\nu_t^\alpha}[\tilde r]
=\int[\tilde r(x)-\tilde r(y)]\,\mathrm d\gamma(x,y).
\label{eq:reward-difference-coupling}
\end{equation}
Using the distance metric $\rho$ from \cref{def:background-wasserstein}, the $L$-Lipschitz condition on $\tilde r$ implies
\begin{equation}
\tilde r(x)-\tilde r(y)\ge-L\rho(x,y).
\end{equation}
Substituting into \cref{eq:reward-difference-coupling} yields
\begin{equation}
\mathbb E_{\widehat\nu_t}[\tilde r]-\mathbb E_{\nu_t^\alpha}[\tilde r]
\ge-L\int\rho(x,y)\,\mathrm d\gamma(x,y).
\label{eq:reward-difference-distance}
\end{equation}
To express the bound in \cref{eq:reward-difference-distance} in terms of $W_2$, we apply the Cauchy--Schwarz inequality to the functions $\rho(x,y)$ and $1$. Since $\gamma$ is a probability measure,
\begin{equation}
\begin{aligned}
&\int\rho(x,y)\,\mathrm d\gamma(x,y)\\
&\le\left[\int\rho(x,y)^2\,\mathrm d\gamma(x,y)\right]^{1/2}
\left[\int1^2\,\mathrm d\gamma(x,y)\right]^{1/2}\\
&=\left[\int\rho(x,y)^2\,\mathrm d\gamma(x,y)\right]^{1/2}.
\end{aligned}
\label{eq:coupling-cauchy-schwarz}
\end{equation}
Multiplying \cref{eq:coupling-cauchy-schwarz} by $-L$ reverses the inequality. Combining with \cref{eq:reward-difference-distance} gives
\begin{equation}
\begin{aligned}
&\mathbb E_{\widehat\nu_t}[\tilde r]-\mathbb E_{\nu_t^\alpha}[\tilde r]
\ge-L\int\rho(x,y)\,\mathrm d\gamma(x,y)\\
&\ge-L\left[\int\rho(x,y)^2\,\mathrm d\gamma(x,y)\right]^{1/2}.
\end{aligned}
\label{eq:reward-difference-quadratic}
\end{equation}
\Cref{eq:reward-difference-quadratic} holds for every feasible coupling. Taking the supremum of its right-hand side amounts to taking the infimum of the quadratic transport cost. By the definition $W=W_2$ in \cref{def:background-wasserstein},
\begin{equation}
\begin{aligned}
&\mathbb E_{\widehat\nu_t}[\tilde r]-\mathbb E_{\nu_t^\alpha}[\tilde r]\\
&\ge-L\left[\inf_{\gamma\in\Pi(\widehat\nu_t,\nu_t^\alpha)}
\int\rho(x,y)^2\,\mathrm d\gamma(x,y)\right]^{1/2}\\
&=-LW(\widehat\nu_t,\nu_t^\alpha).
\end{aligned}
\end{equation}
Substituting into \cref{eq:realized-gain-decomposition}, we obtain
\begin{equation}
\mathbb E_{\widehat\nu_t}[\tilde r]-\mathbb E_{\mu_t}[\tilde r]
\ge\Delta_R-LW(\widehat\nu_t,\nu_t^\alpha),
\end{equation}
which proves \cref{eq:unified-error-new}.
\end{proof}

\paragraph{Conditional resampling.}
Based on Proposition~\ref{prop:unified-new}, we analyze the expected squared Wasserstein error of conditional resampling through the following corollary.

\begin{appendixcorollary}[Conditional resampling error]
\label[corollary]{cor:conditional-resampling-error}
Fix the current particles and transport plan, with $a_i=1/N$ and $Q_{ij}=N\pi_{t,ij}^\star$. Let $I_i\sim\operatorname{Categorical}(Q_{i:})$ be independent, and define the realized distribution on the predicted clean states as
\begin{equation}
\widehat\nu_t=\frac1N\sum_i\delta_{\hat x_{0\mid t}^{I_i}}.
\label{eq:resampling-realized-measure}
\end{equation}
Then
\begin{equation}
\mathbb E\!\left[W_2^2(\widehat\nu_t,\nu_t^\alpha)\right]
\le\frac1N\sum_{i,j,k}Q_{ij}Q_{ik}
\rho\!\left(\hat x_{0\mid t}^{j},\hat x_{0\mid t}^{k}\right)^2,
\label{eq:resampling-pairwise-error}
\end{equation}
where the expectation is over the resampling choices.
\end{appendixcorollary}

\begin{proof}
For any realization $\mathbf I=(I_1,\ldots,I_N)$, construct the coupling
\begin{equation}
\gamma_{\mathbf I}=\frac1N\sum_{i,j}Q_{ij}
\delta_{(\hat x_{0\mid t}^{I_i},\hat x_{0\mid t}^{j})}.
\label{eq:resampling-coupling}
\end{equation}
Its first marginal is $\widehat\nu_t$, since $\sum_jQ_{ij}=1$. Its second marginal is $\nu_t^\alpha$, since
\begin{equation}
\frac1N\sum_iQ_{ij}=\sum_i\pi_{t,ij}^\star=b_j^\alpha.
\label{eq:resampling-target-marginal}
\end{equation}
Thus $\gamma_{\mathbf I}\in\Pi(\widehat\nu_t,\nu_t^\alpha)$. Substituting the coupling in \cref{eq:resampling-coupling} into the definition of $W_2$ gives
\begin{equation}
W_2^2(\widehat\nu_t,\nu_t^\alpha)
\le\frac1N\sum_{i,j}Q_{ij}
\rho\!\left(\hat x_{0\mid t}^{I_i},\hat x_{0\mid t}^{j}\right)^2.
\label{eq:resampling-realization-bound}
\end{equation}
Taking expectations in \cref{eq:resampling-realization-bound} and using $\Pr(I_i=k)=Q_{ik}$, we obtain
\begin{equation}
\mathbb E\!\left[W_2^2(\widehat\nu_t,\nu_t^\alpha)\right]
\le\frac1N\sum_{i,j,k}Q_{ij}Q_{ik}
\rho\!\left(\hat x_{0\mid t}^{j},\hat x_{0\mid t}^{k}\right)^2,
\end{equation}
which proves \cref{eq:resampling-pairwise-error}.
\end{proof}

Using \cref{cor:conditional-resampling-error}, we fix the reward-tilted target and examine how geometry-induced conditional distributions affect the realization-error bound relative to the shared distribution obtained without geometry. For this comparison, take $\rho(x,y)=\|x-y\|$ in the predicted clean state space. With constant transport cost, the entropy-maximizing coupling is $\pi_{t,ij}^{0}=a_i b_j^\alpha$, giving the shared conditional distribution $Q_{ij}^{0}=b_j^\alpha$. If $\widehat\nu_t^{0}$ denotes the corresponding resampled distribution, substituting $Q^0$ into \cref{eq:resampling-pairwise-error} gives
\begin{equation}
\begin{aligned}
&\mathbb E\!\left[W_2^2(\widehat\nu_t^{0},\nu_t^\alpha)\right]
\le\sum_{j,k}b_j^\alpha b_k^\alpha
\|\hat x_{0\mid t}^{j}-\hat x_{0\mid t}^{k}\|^2\\
&=2\sum_jb_j^\alpha
\left\|\hat x_{0\mid t}^{j}-\sum_kb_k^\alpha\hat x_{0\mid t}^{k}\right\|^2.
\end{aligned}
\label{eq:resampling-no-geometry-bound}
\end{equation}
With geometric costs, the conditional means are
\begin{equation}
\bar x_{0\mid t}^{i}=\sum_jQ_{ij}\hat x_{0\mid t}^{j}.
\label{eq:conditional-mean}
\end{equation}
Expanding the pairwise squared distances in \cref{eq:resampling-pairwise-error} gives
\begin{equation}
\mathbb E\!\left[W_2^2(\widehat\nu_t,\nu_t^\alpha)\right]
\le\frac2N\sum_{i,j}Q_{ij}
\|\hat x_{0\mid t}^{j}-\bar x_{0\mid t}^{i}\|^2.
\label{eq:resampling-conditional-spread-bound}
\end{equation}
To compare \cref{eq:resampling-no-geometry-bound,eq:resampling-conditional-spread-bound}, expand each squared distance around its conditional mean. The cross terms vanish because $\sum_jQ_{ij}(\hat x_{0\mid t}^{j}-\bar x_{0\mid t}^{i})=0$. Together with \cref{eq:resampling-target-marginal}, this yields
\begin{equation}
\begin{aligned}
&\frac2N\sum_{i,j}Q_{ij}\|\hat x_{0\mid t}^{j}-\bar x_{0\mid t}^{i}\|^2\\
&=2\sum_jb_j^\alpha
\left\|\hat x_{0\mid t}^{j}-\sum_kb_k^\alpha\hat x_{0\mid t}^{k}\right\|^2\\
&\quad-\frac2N\sum_i
\left\|\bar x_{0\mid t}^{i}-\sum_kb_k^\alpha\hat x_{0\mid t}^{k}\right\|^2.
\end{aligned}
\label{eq:resampling-bound-comparison}
\end{equation}
\Cref{eq:resampling-bound-comparison} shows that source-specific conditional allocation yields an error bound no larger than shared-distribution resampling, with a strict reduction when the conditional means differ. In OT-steering, geometric costs determine this allocation through the transport preferences characterized in Proposition~\ref{prop:geometry-new}.

\paragraph{Greedy selection.}
Based on Proposition~\ref{prop:unified-new}, we analyze the deterministic realization error of Max selection.

\begin{appendixcorollary}[Max selection error]
\label[corollary]{cor:max-selection-error}
Fix the current particles and transport plan, with $a_i=1/N$, $Q_{ij}=N\pi_{t,ij}^\star$, and $\rho(x,y)=\|x-y\|$. Let
\begin{equation}
I_i^\star\in\arg\max_jQ_{ij},\qquad
\widehat\nu_t=\frac1N\sum_i\delta_{\hat x_{0\mid t}^{I_i^\star}}.
\label{eq:max-realized-measure}
\end{equation}
Using the conditional means in \cref{eq:conditional-mean}, we have
\begin{equation}
\begin{aligned}
&W_2^2(\widehat\nu_t,\nu_t^\alpha)\\
&\le\frac1N\sum_{i,j}Q_{ij}
\|\hat x_{0\mid t}^{I_i^\star}-\hat x_{0\mid t}^{j}\|^2\\
&=\frac1N\sum_i\Bigl[
\sum_jQ_{ij}\|\hat x_{0\mid t}^{j}-\bar x_{0\mid t}^{i}\|^2
+\|\hat x_{0\mid t}^{I_i^\star}-\bar x_{0\mid t}^{i}\|^2\Bigr].
\end{aligned}
\label{eq:max-error-decomposition}
\end{equation}
\end{appendixcorollary}

\begin{proof}
Set $\mathbf I=(I_1^\star,\ldots,I_N^\star)$ in the coupling in \cref{eq:resampling-coupling}. Its first marginal is $\widehat\nu_t$, and \cref{eq:resampling-target-marginal} gives its second marginal $\nu_t^\alpha$. Applying \cref{eq:resampling-realization-bound} yields the first inequality in \cref{eq:max-error-decomposition}.

For the equality, decompose each displacement as
\begin{equation}
\hat x_{0\mid t}^{I_i^\star}-\hat x_{0\mid t}^{j}
=(\hat x_{0\mid t}^{I_i^\star}-\bar x_{0\mid t}^{i})
+(\bar x_{0\mid t}^{i}-\hat x_{0\mid t}^{j}).
\label{eq:max-displacement-decomposition}
\end{equation}
Square \cref{eq:max-displacement-decomposition} and sum over $j$ with weights $Q_{ij}$. The cross term vanishes because $\sum_jQ_{ij}(\bar x_{0\mid t}^{i}-\hat x_{0\mid t}^{j})=0$, while $\sum_jQ_{ij}=1$ leaves the squared displacement of the selected particle from the conditional mean. Averaging over $i$ gives the equality in \cref{eq:max-error-decomposition}.
\end{proof}

Based on \cref{cor:conditional-resampling-error,cor:max-selection-error}, we compare the realization error bounds of conditional resampling and greedy selection. Retaining both directions of pairs involving the selected particle gives
\begin{equation}
\begin{aligned}
&\sum_{j,k}Q_{ij}Q_{ik}
\|\hat x_{0\mid t}^{j}-\hat x_{0\mid t}^{k}\|^2\\
&\ge2Q_{iI_i^\star}\sum_jQ_{ij}
\|\hat x_{0\mid t}^{I_i^\star}-\hat x_{0\mid t}^{j}\|^2.
\end{aligned}
\label{eq:max-dominant-probability}
\end{equation}
Intuitively, if $\max_jQ_{ij}\ge1/2$ for every $i$, averaging \cref{eq:max-dominant-probability} and applying \cref{eq:max-error-decomposition,eq:resampling-conditional-spread-bound} yields
\begin{equation}
\sum_i\|\hat x_{0\mid t}^{I_i^\star}-\bar x_{0\mid t}^{i}\|^2
\le\sum_{i,j}Q_{ij}\|\hat x_{0\mid t}^{j}-\bar x_{0\mid t}^{i}\|^2.
\label{eq:max-resampling-criterion}
\end{equation}
Thus, the Max bound is no larger than the expected resampling bound. This supports using Max when conditional distributions have dominant particles, providing a theoretical basis for the design in \cref{sec:dta} motivated by this behavior with small particle populations.

We further study when greedy selection minimizes marginal error among all discrete selections of $N$ equally weighted particles, as characterized by Proposition~\ref{prop:max-integer-alignment}.

\begin{appendixproposition}[Optimal integer marginal alignment]
\label[proposition]{prop:max-integer-alignment}
Let $Q$ be a nonnegative matrix satisfying $\sum_jQ_{ij}=1$ and $\sum_iQ_{ij}=Nb_j^\alpha$, and let $I_i^\star\in\arg\max_jQ_{ij}$. Define the count vector by $n_j(I^\star)=\sum_i\mathbf1\{I_i^\star=j\}$. If
\begin{equation}
\sum_i(1-\max_jQ_{ij})<\frac12,
\label{eq:max-integer-concentration}
\end{equation}
then $n(I^\star)$ is the unique solution to
\begin{equation}
\min_{n\in\mathbb Z_{\ge0}^{N},\,\sum_jn_j=N}
\|n-Nb^\alpha\|_p,
\label{eq:max-integer-optimum}
\end{equation}
where $p\in\{1,2,\infty\}$. Max therefore optimally aligns integer marginals among all selections of $N$ equally weighted particles.
\end{appendixproposition}

\begin{proof}
For every $i,j$, $|\mathbf1\{I_i^\star=j\}-Q_{ij}|\le1-\max_kQ_{ik}$. Using the column-sum constraint and \cref{eq:max-integer-concentration}, we obtain
\begin{equation}
\begin{aligned}
|n_j(I^\star)-Nb_j^\alpha|
&=\left|\sum_i\bigl(\mathbf1\{I_i^\star=j\}-Q_{ij}\bigr)\right|\\
&\le\sum_i(1-\max_kQ_{ik})<\tfrac12.
\end{aligned}
\label{eq:max-marginal-count-error}
\end{equation}
For any other feasible integer vector $m\ne n(I^\star)$, each changed coordinate satisfies $|m_j-n_j(I^\star)|\ge1$. By the reverse triangle inequality and \cref{eq:max-marginal-count-error},
\begin{equation}
\begin{aligned}
|m_j-Nb_j^\alpha|
&\ge1-|n_j(I^\star)-Nb_j^\alpha|\\
&>\tfrac12>|n_j(I^\star)-Nb_j^\alpha|.
\end{aligned}
\label{eq:max-integer-coordinate-comparison}
\end{equation}
Thus, every changed coordinate has strictly larger error, proving strict optimality for $p=1,2$. For $p=\infty$, \cref{eq:max-integer-coordinate-comparison,eq:max-marginal-count-error} gives $\|m-Nb^\alpha\|_\infty>1/2>\|n(I^\star)-Nb^\alpha\|_\infty$. Since $n(I^\star)$ is feasible, it is the unique minimizer in \cref{eq:max-integer-optimum}.
\end{proof}

Proposition~\ref{prop:max-integer-alignment} identifies a condition on the conditional distributions under which Max achieves globally optimal integer marginal alignment. In future work, we will investigate adaptive steering mechanisms that use this condition to guide the choice of particle selection strategies.

\paragraph{Barycentric updates.}
Based on Proposition~\ref{prop:unified-new}, we analyze the realization error of barycentric transport. Each conditional distribution is represented by its mean, so the approximation error is controlled by the distances of its particles from that mean.

\begin{appendixcorollary}[Barycentric transport error]
\label[corollary]{cor:barycentric-error}
Fix the current particles and transport plan, with $a_i=1/N$, $Q_{ij}=N\pi_{t,ij}^\star$, and $\rho(x,y)=\|x-y\|$. Replacing each conditional distribution by its mean in \cref{eq:conditional-mean} gives
\begin{equation}
\bar\nu_t=\frac1N\sum_i\delta_{\bar x_{0\mid t}^{i}}.
\label{eq:barycentric-realized-measure}
\end{equation}
Its squared Wasserstein error is bounded by the average conditional squared distance,
\begin{equation}
W_2^2(\bar\nu_t,\nu_t^\alpha)
\le\frac1N\sum_{i,j}Q_{ij}\|\hat x_{0\mid t}^{j}-\bar x_{0\mid t}^{i}\|^2.
\label{eq:barycentric-error-bound}
\end{equation}
\end{appendixcorollary}

\begin{proof}
For each row $i$, couple its barycenter $\bar x_{0\mid t}^{i}$ to the target particles with masses $Q_{ij}/N$. This gives
\begin{equation}
\gamma_{\mathrm B}=\frac1N\sum_{i,j}Q_{ij}
\delta_{(\bar x_{0\mid t}^{i},\hat x_{0\mid t}^{j})}.
\label{eq:barycentric-coupling}
\end{equation}
Since $\sum_jQ_{ij}=1$, its first marginal is $\bar\nu_t$. By \cref{eq:resampling-target-marginal}, the mass assigned to target particle $j$ is $N^{-1}\sum_iQ_{ij}=b_j^\alpha$, so its second marginal is $\nu_t^\alpha$. Thus, $\gamma_{\mathrm B}$ is a feasible coupling. By the definition of $W_2$ in \cref{def:background-wasserstein},
\begin{equation}
\begin{aligned}
W_2^2(\bar\nu_t,\nu_t^\alpha)
&\le\int\|x-y\|^2\,\mathrm d\gamma_{\mathrm B}(x,y)\\
&=\frac1N\sum_{i,j}Q_{ij}\|\hat x_{0\mid t}^{j}-\bar x_{0\mid t}^{i}\|^2,
\end{aligned}
\label{eq:barycentric-coupling-cost}
\end{equation}
which proves \cref{eq:barycentric-error-bound}.
\end{proof}

For a fixed transport plan and a finite particle population, barycentric transport represents each conditional distribution by its mean, minimizing the coupling-based upper bound on the squared Wasserstein error. For arbitrary representative locations $y_i$, this follows from
\begin{equation}
\begin{aligned}
&\frac1N\sum_{i,j}Q_{ij}\|y_i-\hat x_{0\mid t}^{j}\|^2\\
&=\frac1N\sum_i\left[\sum_jQ_{ij}\|\hat x_{0\mid t}^{j}-\bar x_{0\mid t}^{i}\|^2
+\|y_i-\bar x_{0\mid t}^{i}\|^2\right].
\end{aligned}
\label{eq:barycentric-representative-optimality}
\end{equation}
Compared with discrete selection, it incorporates information from multiple particles and permits updates beyond the existing particle locations, motivating our BTS design in \cref{sec:bta}. In generative steering, averaging particles can move them away from the distribution expected by the sampler. We therefore interpolate predicted clean latents in \cref{eq:bta-barycenter}, where particle geometry reflects estimated image content.

\subsection{SMC Variant}
\label{sec:smc-discussion}
\label{sec:smc-variant}
OT-steering can be incorporated into SMC by combining sequential importance weighting with transport-based conditional resampling. Let $p_{\mathrm{base}}(x_0\mid c)$ be the output distribution of a fixed reference sampler. We consider the terminal target
\begin{equation}
p_\lambda(x_0\mid c)=Z^{-1}p_{\mathrm{base}}(x_0\mid c)e^{\lambda r(x_0,c)},
\label{eq:smc-terminal-target}
\end{equation}
where $\lambda>0$ and $Z=\mathbb E_{p_{\mathrm{base}}}[e^{\lambda r(x_0,c)}]\in(0,\infty)$. Both $\lambda$ and $\beta$ control reward selectivity: $\lambda$ scales raw rewards in the SMC target, whereas $\beta$ scales z-score-normalized rewards in OT-steering. This construction sets $\alpha=0$ in \cref{eq:target-marginal-smoothing}.

Following FK-steering~\cite{singhal2025general}, let $1=t_0>\cdots>t_K=0$ and choose positive potentials $h_t$ with $h_0(x)=e^{\lambda r(x,c)}$. Propagate particles with the reference sampler and use incremental weights
\begin{equation}
G_k(x_{t_{k-1}},x_{t_k})=
\frac{h_{t_k}(x_{t_k})}{h_{t_{k-1}}(x_{t_{k-1}})}.
\label{eq:smc-incremental-potential}
\end{equation}
For example, $h_t(x_t)=e^{\lambda r(\hat x_{0\mid t}(x_t),c)}$, with $\hat x_{0\mid0}(x_0)=x_0$. Sample initial particles from the reference noise distribution and initialize their weights proportionally to $h_{t_0}$. The path weights telescope:
\begin{equation}
h_{t_0}(x_{t_0})\prod_{k=1}^{K}G_k(x_{t_{k-1}},x_{t_k})
=e^{\lambda r(x_0,c)}.
\label{eq:smc-telescoping}
\end{equation}
Thus, the weighted reference path law has terminal marginal \cref{eq:smc-terminal-target}. At each step, normalize $w_{k-1}^iG_k^i$ to obtain the ancestor weights $a_k^i$.

Place the weighted ancestors on the source side and $N$ equally weighted output slots on the target side. This reverses the uniform-to-weighted convention by transposing the plan and cost matrix. Solve OT with marginals $a_k$ and $b_k^j=1/N$, using predicted clean states to compute geometric costs. Each output slot independently selects an ancestor through
\begin{equation}
Q_{k,ij}^{\mathrm{SMC}}=N\pi_{k,ij}^{\mathrm{SMC},\star},
\qquad I_j\sim\operatorname{Categorical}(Q_{k,\cdot j}^{\mathrm{SMC}}).
\label{eq:smc-resampling}
\end{equation}
Copy the selected noisy states and ancestral potential values, and reset weights to $1/N$. For any bounded test function $f$, the transport marginals give
\begin{equation}
\mathbb E\!\left[\frac1N\sum_jf(x_{t_k}^{I_j})\,\middle|\,\{x_{t_k}^i,a_k^i\}_i\right]
=\sum_i a_k^if(x_{t_k}^i).
\label{eq:smc-unbiased-marginal}
\end{equation}
Hence, resampling is conditionally unbiased, with conditional variance at most $\|f\|_\infty^2/N$. For a fixed number of steps and bounded positive initial and incremental weights, induction over propagation, weighting, and resampling gives consistency for \cref{eq:smc-terminal-target} as $N\to\infty$.

\paragraph{Relation to OT particle filtering.}
Reich~\cite{reich2013nonparametric} studies OT ensemble transforms for Bayesian inference, including conditional resampling and barycentric updates. Corenflos et al.~\cite{corenflos2021differentiable} develop differentiable particle filtering through entropy-regularized OT. OT-steering shares these transport principles and adapts them to reward-guided diffusion and flow matching generation. Rewards and geometry are evaluated on predicted clean states, while DTS selects current noisy trajectories. C-DTS adds capacity and coverage constraints, and BTS combines clean-state barycentric updates with elite retention and independent noise reconstruction. The distinction lies in these generative steering designs and their evaluation across stochastic and deterministic samplers.

\section{Additional Results}
\label{sec:additional-results}
To further validate the effectiveness of OT-steering, we conduct experiments on additional models and datasets, along with more extensive hyperparameter analysis.
Unless otherwise specified, OT-steering uses cosine cost, entropic regularization $\varepsilon=0.2$, 100 Sinkhorn iterations, and z-score reward normalization.

\subsection{Results across Random Seeds on SDXL}
\label{sec:sdxl-random-seeds}

We further conduct experiments across random seeds on SDXL to evaluate the effectiveness of our methods. We perform inference-time scaling with five additional random seeds beyond the seed used in the main paper. Due to computational constraints, we compare our methods with BoN and the representative baseline FKD. We follow the parameter and dataset settings in \Cref{tab:sdxl-main} without additional parameter tuning.

As shown in \Cref{tab:sdxl-random-seeds}, DTS and C-DTS maintain performance gains across random seeds. On the ImageReward dataset, both methods achieve strong reward alignment, with improvements also reflected in HPS. On GenEval, DTS and C-DTS achieve the highest and second-highest overall scores, respectively, improving the average performance of the 4-particle setting over BoN. These results show that steering improves performance over BoN with 4 particles for most of the evaluated random seeds. These results extend the single-seed comparisons to multiple random initializations and further support the effectiveness and robustness of geometry-aware steering in reward alignment, image quality, and compositional generation.

\begin{table*}[t]
\centering
\caption{Comparison across random seeds using SDXL on the GenEval and ImageReward datasets. We report means with standard deviations as subscripts for the final particle with the highest ImageReward. GenEval statistics use five random seeds and sample standard deviations. We highlight the \protect\colorbox{resultbest}{top} and \protect\colorbox{resultsecond}{second} highest means within each column.}
\label{tab:sdxl-random-seeds}
\begingroup
\footnotesize
\setlength{\tabcolsep}{0.5pt}
\renewcommand{\arraystretch}{1.15}
\begin{tabular*}{\textwidth}{@{\extracolsep{\fill}}l*{9}{c}@{}}
\toprule
& \multicolumn{7}{c}{GenEval dataset} & \multicolumn{2}{c}{ImageReward dataset} \\
\cmidrule(lr){2-8}\cmidrule(lr){9-10}
Method & Single$\uparrow$ & Two$\uparrow$ & Counting$\uparrow$ & Colors$\uparrow$ & Position$\uparrow$ & Color Attr.$\uparrow$ & Overall$\uparrow$ & ImageReward$\uparrow$ & HPS$\uparrow$ \\
\midrule
BoN & \cellcolor{resultbest}$0.9950_{\pm 0.0068}$ & \cellcolor{resultbest}$0.8929_{\pm 0.0300}$ & $0.6150_{\pm 0.0105}$ & $0.9021_{\pm 0.0139}$ & $0.1380_{\pm 0.0228}$ & $0.3400_{\pm 0.0200}$ & $0.6472_{\pm 0.0110}$ & $1.2832_{\pm 0.0084}$ & $0.3012_{\pm 0.0005}$ \\
FKD & \cellcolor{resultsecond}$0.9900_{\pm 0.0105}$ & $0.8707_{\pm 0.0381}$ & $0.6325_{\pm 0.0288}$ & $0.9021_{\pm 0.0175}$ & \cellcolor{resultbest}$0.1440_{\pm 0.0230}$ & $0.3380_{\pm 0.0482}$ & $0.6462_{\pm 0.0189}$ & $1.3029_{\pm 0.0136}$ & $0.3015_{\pm 0.0001}$ \\
DTS & \cellcolor{resultbest}$0.9950_{\pm 0.0068}$ & \cellcolor{resultsecond}$0.8869_{\pm 0.0298}$ & \cellcolor{resultsecond}$0.6575_{\pm 0.0360}$ & \cellcolor{resultbest}$0.9106_{\pm 0.0245}$ & \cellcolor{resultsecond}$0.1420_{\pm 0.0370}$ & \cellcolor{resultbest}$0.3500_{\pm 0.0292}$ & \cellcolor{resultbest}$0.6570_{\pm 0.0145}$ & \cellcolor{resultbest}$1.3431_{\pm 0.0100}$ & \cellcolor{resultbest}$0.3024_{\pm 0.0003}$ \\
C-DTS & \cellcolor{resultbest}$0.9950_{\pm 0.0068}$ & \cellcolor{resultsecond}$0.8869_{\pm 0.0230}$ & \cellcolor{resultbest}$0.6625_{\pm 0.0375}$ & \cellcolor{resultsecond}$0.9085_{\pm 0.0245}$ & $0.1380_{\pm 0.0327}$ & \cellcolor{resultsecond}$0.3420_{\pm 0.0239}$ & \cellcolor{resultsecond}$0.6555_{\pm 0.0195}$ & \cellcolor{resultsecond}$1.3379_{\pm 0.0079}$ & \cellcolor{resultsecond}$0.3023_{\pm 0.0005}$ \\
\bottomrule
\end{tabular*}
\endgroup
\end{table*}

\subsection{Results across Random Seeds on SD1.5}
\label{sec:sd15-random-seeds}
We further conduct comparative experiments on SD1.5 using three random seeds and report the mean and standard deviation for our method and all baselines. Except for an image resolution of $512\times512$, all settings follow the SDXL configuration in \Cref{tab:sdxl-parameter-details}. To further assess the effectiveness of steering, we additionally evaluate human preference with PickScore, aesthetics with Aesthetic, and semantic alignment with CLIP. These evaluators are not used during optimization, allowing us to assess the generalization of steering beyond the guidance reward.

As shown in \Cref{tab:sd15-additional-comparison}, DTS achieves the highest GenEval, HPS, and Aesthetic scores. It ranks second in ImageReward and PickScore, achieving competitive results with the SOTA baseline VASR. Compared with BoN, DTS improves all six metrics, including a 1.63-percentage-point gain in GenEval. These results extend the benefits of jointly modeling rewards and particle geometry to SD1.5, improving reward alignment and compositional generation while maintaining competitive image quality across multiple evaluators. They further demonstrate the generalizability of OT-steering.

\begin{table*}[t]
\centering
\caption{Comparison on the GenEval dataset~\cite{ghosh2023geneval} using SD1.5~\cite{rombach2022high}. We evaluate the ImageReward-selected best-of-4 image for each prompt and report means across three random seeds, with cross-seed standard deviations as subscripts. We highlight the \protect\colorbox{resultbest}{best} and \protect\colorbox{resultsecond}{second-best} results within each column.}
\label{tab:sd15-additional-comparison}
\begingroup
\footnotesize
\setlength{\tabcolsep}{2pt}
\renewcommand{\arraystretch}{1.15}
\begin{tabular*}{\textwidth}{@{\extracolsep{\fill}}lcccccc@{}}
\toprule
Method & GenEval$\uparrow$ & ImageReward$\uparrow$ & HPS$\uparrow$ & PickScore$\uparrow$ & Aesthetic$\uparrow$ & CLIP$\uparrow$ \\
\midrule
BoN & $0.5458_{\pm 0.0113}$ & $0.7527_{\pm 0.0191}$ & $0.2779_{\pm 0.0013}$ & $0.2222_{\pm 0.0003}$ & $5.3214_{\pm 0.0028}$ & $0.2842_{\pm 0.0005}$ \\
FKD~\cite{singhal2025general} & $0.5243_{\pm 0.0143}$ & $0.7933_{\pm 0.0577}$ & $0.2759_{\pm 0.0026}$ & $0.2217_{\pm 0.0004}$ & $5.3297_{\pm 0.0110}$ & $0.2824_{\pm 0.0015}$ \\
VASR~\cite{shekhar2026vasr} & \cellcolor{resultsecond}$0.5608_{\pm 0.0014}$ & \cellcolor{resultbest}$0.8524_{\pm 0.0277}$ & \cellcolor{resultbest}$0.2796_{\pm 0.0013}$ & \cellcolor{resultbest}$0.2228_{\pm 0.0003}$ & \cellcolor{resultsecond}$5.3392_{\pm 0.0195}$ & \cellcolor{resultsecond}$0.2849_{\pm 0.0010}$ \\
BFS~\cite{zhang2026inference} & $0.5578_{\pm 0.0155}$ & $0.8467_{\pm 0.0169}$ & \cellcolor{resultsecond}$0.2789_{\pm 0.0010}$ & $0.2225_{\pm 0.0003}$ & $5.3292_{\pm 0.0126}$ & \cellcolor{resultbest}$0.2850_{\pm 0.0007}$ \\
\midrule
DTS & \cellcolor{resultbest}$0.5621_{\pm 0.0047}$ & \cellcolor{resultsecond}$0.8499_{\pm 0.0336}$ & \cellcolor{resultbest}$0.2796_{\pm 0.0014}$ & \cellcolor{resultsecond}$0.2227_{\pm 0.0003}$ & \cellcolor{resultbest}$5.3397_{\pm 0.0121}$ & $0.2846_{\pm 0.0010}$ \\
\bottomrule
\end{tabular*}
\endgroup
\end{table*}

\subsection{Additional Comparisons on Z-Image}
\label{sec:zimage-comparisons}
We further evaluate BTS using the official Z-Image 6B model, comparing it with BoN and NR-SMC on all 553 prompts in GenEval. We follow the parameter settings in \Cref{tab:bts-parameter-details}, with a guidance scale of 5.0 for Z-Image. We report ImageReward and the GenEval macro-average over six tasks: Mean evaluates all candidate images, while Best evaluates the image with the highest ImageReward score for each prompt.

\Cref{tab:zimage-comparisons} shows that BTS achieves the highest GenEval and ImageReward under both evaluation protocols. Compared with BoN, BTS improves Best GenEval by 1.25 percentage points and Best ImageReward by 1.26\%. Its gains in both Mean and Best indicate improvements in the candidate population and the final selected images. These results support the use of barycentric exploration on an additional generative backbone and further demonstrate the applicability of BTS across models.

\begin{table}[htbp]
\centering
\caption{Comparison on the GenEval dataset~\cite{ghosh2023geneval} using Z-Image 6B~\cite{cai2025z}. Mean evaluates all candidate images; Best evaluates the final particle with the highest ImageReward score for each prompt. We highlight the \protect\colorbox{resultbest}{top} and \protect\colorbox{resultsecond}{second} highest results within each column.}
\label{tab:zimage-comparisons}
\begingroup
\small
\setlength{\tabcolsep}{3pt}
\renewcommand{\arraystretch}{1.15}
\begin{tabular*}{\columnwidth}{@{\extracolsep{\fill}}lcccc@{}}
\toprule
& \multicolumn{2}{c}{GenEval} & \multicolumn{2}{c}{ImageReward} \\
\cmidrule(lr){2-3}\cmidrule(l){4-5}
Method & Mean$\uparrow$ & Best$\uparrow$ & Mean$\uparrow$ & Best$\uparrow$ \\
\midrule
BoN & 0.7507 & 0.7783 & 1.1026 & \cellcolor{resultsecond}1.3843 \\
NR-SMC~\cite{lian2026test} & \cellcolor{resultsecond}0.7626 & \cellcolor{resultsecond}0.7875 & \cellcolor{resultsecond}1.2411 & 1.3586 \\
\textbf{BTS} & \cellcolor{resultbest}0.7797 & \cellcolor{resultbest}0.7908 & \cellcolor{resultbest}1.3163 & \cellcolor{resultbest}1.4017 \\
\bottomrule
\end{tabular*}
\endgroup
\end{table}

\subsection{Additional Results on T2I-CompBench}
\label{sec:t2i-compbench-results}
We further assess the ability of BTS to improve upon deterministic sampling baselines. We evaluate BoN and BTS on T2I-CompBench using deterministic samplers. We use 900 prompts covering color, shape, and texture attribute binding, with 300 prompts per subtask. Due to computational constraints, we apply only two steering interventions, at denoising indices 10 and 20 (zero-based), for a concise evaluation of our method's effectiveness. In addition to reward alignment and the preference metric HPS, we use the benchmark's BLIP-VQA (BVQA) metric to evaluate attribute-binding ability. We report results averaged over all particles and for the final particle selected by ImageReward.

As shown in \Cref{tab:t2i-compbench-results,tab:t2i-compbench-mean}, BTS improves ImageReward, HPS, and BVQA over BoN on all three backbones under both evaluation protocols. The gains in mean ImageReward show that steering improves reward alignment across the particle population, while the improvements in the selected-particle results demonstrate that these gains also benefit the final output. In particular, BTS increases BVQA for both the average and selected particles, indicating improved attribute binding on the color, shape, and texture subtasks. The accompanying HPS gains further show that these improvements extend to a preference metric not used for guidance.

These gains are obtained with only two steering interventions, demonstrating that BTS can improve deterministic sampling with infrequent intervention. By combining information from multiple particles through transport barycenters, BTS introduces alternative trajectories into the deterministic generation process. The improvements across FLUX.1, SD3.5, and FLUX.2 support this design across different flow matching backbones. Together, these results extend our findings beyond GenEval and show that BTS improves reward alignment, preference quality, and compositional generation at both the particle-population and final-output levels.

\begin{table}[htbp]
\centering
\caption{Best-particle results on T2I-CompBench. We highlight the \protect\colorbox{resultbest}{top} and \protect\colorbox{resultsecond}{second} highest results within each model and metric.}
\label{tab:t2i-compbench-results}
\begingroup
\small
\setlength{\tabcolsep}{2pt}
\renewcommand{\arraystretch}{1.15}
\begin{tabular*}{\columnwidth}{@{\extracolsep{\fill}}llccc@{}}
\toprule
Model & Method & ImageReward$\uparrow$ & HPS$\uparrow$ & BVQA$\uparrow$ \\
\midrule
\multirow{2}{*}{FLUX.1} & BoN & \cellcolor{resultsecond}1.4007 & \cellcolor{resultsecond}0.2988 & \cellcolor{resultsecond}0.6914 \\
& BTS & \cellcolor{resultbest}1.4618 & \cellcolor{resultbest}0.2989 & \cellcolor{resultbest}0.6962 \\
\midrule
\multirow{2}{*}{SD3.5} & BoN & \cellcolor{resultsecond}1.4875 & \cellcolor{resultsecond}0.2917 & \cellcolor{resultsecond}0.7470 \\
& BTS & \cellcolor{resultbest}1.5321 & \cellcolor{resultbest}0.2920 & \cellcolor{resultbest}0.7556 \\
\midrule
\multirow{2}{*}{FLUX.2} & BoN & \cellcolor{resultsecond}1.3775 & \cellcolor{resultsecond}0.2860 & \cellcolor{resultsecond}0.7300 \\
& BTS & \cellcolor{resultbest}1.4041 & \cellcolor{resultbest}0.2864 & \cellcolor{resultbest}0.7355 \\
\bottomrule
\end{tabular*}
\endgroup
\end{table}

\begin{table}[htbp]
\centering
\caption{Results averaged over all particles on T2I-CompBench. We highlight the \protect\colorbox{resultbest}{top} and \protect\colorbox{resultsecond}{second} highest results within each model and metric.}
\label{tab:t2i-compbench-mean}
\begingroup
\small
\setlength{\tabcolsep}{2pt}
\renewcommand{\arraystretch}{1.15}
\begin{tabular*}{\columnwidth}{@{\extracolsep{\fill}}llccc@{}}
\toprule
Model & Method & ImageReward$\uparrow$ & HPS$\uparrow$ & BVQA$\uparrow$ \\
\midrule
\multirow{2}{*}{FLUX.1} & BoN & \cellcolor{resultsecond}1.0000 & \cellcolor{resultsecond}0.2920 & \cellcolor{resultsecond}0.6334 \\
& BTS & \cellcolor{resultbest}1.2842 & \cellcolor{resultbest}0.2954 & \cellcolor{resultbest}0.6737 \\
\midrule
\multirow{2}{*}{SD3.5} & BoN & \cellcolor{resultsecond}1.1725 & \cellcolor{resultsecond}0.2858 & \cellcolor{resultsecond}0.7107 \\
& BTS & \cellcolor{resultbest}1.3758 & \cellcolor{resultbest}0.2884 & \cellcolor{resultbest}0.7415 \\
\midrule
\multirow{2}{*}{FLUX.2} & BoN & \cellcolor{resultsecond}0.9506 & \cellcolor{resultsecond}0.2776 & \cellcolor{resultsecond}0.6897 \\
& BTS & \cellcolor{resultbest}1.1471 & \cellcolor{resultbest}0.2799 & \cellcolor{resultbest}0.7056 \\
\bottomrule
\end{tabular*}
\endgroup
\end{table}

\subsection{Resampling Comparisons with 16 Particles}
\label{sec:resampling-16-particles}
In this section, we further compare the two realizations of DTS. With 16 particles, we follow the parameter settings in \Cref{tab:particle-parameter-details} and replace Max selection with resampling. For C-DTS, we use the rejection-sampling procedure in \Cref{alg:cdts} to enforce the constraints. We evaluate the final particle with the highest ImageReward score.

As shown in \Cref{tab:resampling-16-comparison}, resampling outperforms Max in both reward alignment and the additional metrics with 16 particles, contrasting with our small-particle ablation results. Our analysis of the transport plans indicates that larger particle populations contain more particles with similar rewards and comparable conditional transport probabilities. In this setting, greedy Max selection can amplify small probability differences into imbalanced particle counts, increasing the discrepancy from the reward-tilted marginal, consistent with the analysis in \Cref{sec:proof-unified-new}. Increasing reward selectivity can partly address this issue, but excessive reliance on rewards can restrict exploration and impair performance. We therefore recommend resampling for 16 or more particles, as discussed in \Cref{sec:particle-scaling}. In future work, we will explore hybrid strategies combining the two mechanisms. Meanwhile, the capacity and coverage constraints in C-DTS limit excessive particle duplication and retain distinct parents, preserving opportunities for exploration. C-DTS consistently improves performance under both Max and resampling, indicating more robust steering across realization mechanisms and supporting its potential for scaling to larger particle populations.

\begin{table}[htbp]
\centering
\caption{Comparison of Max and resampling on GenEval using SDXL with 16 particles. Max results are from \Cref{tab:sdxl-particle-count}. We highlight the \protect\colorbox{resultbest}{top} and \protect\colorbox{resultsecond}{second} highest results within each metric.}
\label{tab:resampling-16-comparison}
\begingroup
\small
\setlength{\tabcolsep}{2pt}
\renewcommand{\arraystretch}{1.15}
\begin{tabular*}{\columnwidth}{@{\extracolsep{\fill}}llccc@{}}
\toprule
Method & Selection & ImageReward$\uparrow$ & GenEval$\uparrow$ & HPS$\uparrow$ \\
\midrule
DTS & Max & 1.5055 & 0.6707 & 0.3135 \\
C-DTS & Max & 1.5303 & 0.6858 & 0.3136 \\
\midrule
DTS & Resample & \cellcolor{resultsecond}1.5319 & \cellcolor{resultsecond}0.6914 & \cellcolor{resultsecond}0.3142 \\
C-DTS & Resample & \cellcolor{resultbest}1.5353 & \cellcolor{resultbest}0.6932 & \cellcolor{resultbest}0.3143 \\
\bottomrule
\end{tabular*}
\endgroup
\end{table}

\subsection{Guidance with Different Reward Models}
\label{sec:alternative-reward-models}
To further demonstrate the general applicability of OT-steering, we evaluate its performance under different guidance rewards. We use two human-preference reward models, HPS and PickScore, on the ImageReward dataset, whose diverse and complex prompts support the evaluation of image quality and human preferences. We follow the parameter settings in \Cref{tab:sdxl-parameter-details} without additional tuning for either reward model. ImageReward, HPS, and PickScore are all used for evaluation, while only one reward model provides guidance in each experiment.

As shown in \Cref{tab:alternative-reward-models}, DTS achieves the best reward alignment under both guidance models while also improving the other evaluation metrics. These gains extend beyond the reward used for guidance, supporting the flexibility of OT-steering across reward evaluators. The consistent improvements across guidance models further support the value of incorporating particle geometry into reward-guided steering.

\begin{table}[htbp]
\centering
\caption{Comparison with different guidance rewards and 4 particles. Metrics are evaluated on the particle with the highest guidance reward. We highlight the \protect\colorbox{resultbest}{top} and \protect\colorbox{resultsecond}{second} highest results within each block and column.}
\label{tab:alternative-reward-models}
\begingroup
\small
\setlength{\tabcolsep}{3pt}
\renewcommand{\arraystretch}{1.15}
\begin{tabular*}{\columnwidth}{@{\extracolsep{\fill}}lccc@{}}
\toprule
Method & HPS$\uparrow$ & PickScore$\uparrow$ & ImageReward$\uparrow$ \\
\midrule
\multicolumn{4}{@{}l}{\textbf{HPS guidance}} \\
\midrule
BoN & 0.3057 & 0.2186 & 1.0595 \\
FKD & \cellcolor{resultsecond}0.3103 & \cellcolor{resultsecond}0.2194 & \cellcolor{resultsecond}1.1029 \\
DTS & \cellcolor{resultbest}0.3148 & \cellcolor{resultbest}0.2198 & \cellcolor{resultbest}1.1176 \\
\midrule
\multicolumn{4}{@{}l}{\textbf{PickScore guidance}} \\
\midrule
BoN & 0.2993 & 0.2199 & 1.0153 \\
FKD & \cellcolor{resultsecond}0.3034 & \cellcolor{resultsecond}0.2216 & \cellcolor{resultsecond}1.0705 \\
DTS & \cellcolor{resultbest}0.3055 & \cellcolor{resultbest}0.2230 & \cellcolor{resultbest}1.0781 \\
\bottomrule
\end{tabular*}
\endgroup
\end{table}

\subsection{Additional Comparisons on Pruning}
\label{sec:pruning-comparisons}
Progressive Seed Pruning (PSP)~\cite{guimaraes2026inference} introduces an alternative form of inference-time scaling for deterministic samplers by progressively reducing the number of distinct trajectories. Starting with a larger particle population, it evaluates predicted clean images at intermediate denoising steps and retains the top-$K_t$ particles according to their rewards. This allocates more computation to early exploration and concentrates subsequent computation on promising trajectories, achieving better performance than BoN at a matched number of function evaluations (NFE).

Our framework also accommodates progressive pruning. A simple and intuitive adaptation is to solve C-DTS with a stricter coverage constraint that requires exactly $K_t$ distinct parents:
\begin{equation}
\bigl|\{j:n_j(\mathbf I)>0\}\bigr|=K_t.
\label{eq:pruning-coverage}
\end{equation}
We then deduplicate the selected particle trajectories, retaining each parent once and reducing the batch to $K_t$. This yields C-DTS-P, which jointly incorporates rewards and particle geometry into pruning.

We reproduce PSP using its official implementation and follow its sampling configuration on SDXL and FLUX.1. Both models use 64 sampling steps with an $8\rightarrow4\rightarrow2$ particle schedule, pruning after steps 16 and 32. We compare PSP and C-DTS-P on the ImageReward and GenEval datasets and select the final image from the two surviving particles by ImageReward. Following PSP's reliance on stable intermediate reward rankings, we use the reward-tilted marginal without additional smoothing, setting $\alpha=0$. \Cref{tab:pruning-comparison} shows that C-DTS-P improves reward alignment on the ImageReward dataset for both models and achieves additional GenEval gains on FLUX.1. These results support extending OT-steering to pruning through a simple constraint modification. In future work, we will further explore pruning-specific designs, including the integration of unbalanced optimal transport.

\begin{table}[htbp]
\centering
\caption{Pruning comparisons on the ImageReward~\cite{xu2023imagereward} and GenEval~\cite{ghosh2023geneval} datasets using SDXL~\cite{podell2024sdxl} and FLUX.1~\cite{flux2024}. We report the highest ImageReward score per prompt. We highlight the \protect\colorbox{resultbest}{top} and \protect\colorbox{resultsecond}{second} highest results within each model and column.}
\label{tab:pruning-comparison}
\begingroup
\small
\setlength{\tabcolsep}{3pt}
\renewcommand{\arraystretch}{1.15}
\begin{tabular*}{\columnwidth}{@{\extracolsep{\fill}}lccc@{}}
\toprule
& ImageReward & \multicolumn{2}{c}{GenEval} \\
\cmidrule(lr){2-2}\cmidrule(l){3-4}
Method & ImageReward$\uparrow$ & ImageReward$\uparrow$ & GenEval$\uparrow$ \\
\midrule
\multicolumn{4}{@{}l}{\textbf{\textit{SDXL}}} \\
\midrule
PSP~\cite{guimaraes2026inference} & \cellcolor{resultsecond}1.2437 & \cellcolor{resultbest}1.2280 & \cellcolor{resultbest}0.6616 \\
C-DTS-P & \cellcolor{resultbest}1.2445 & \cellcolor{resultsecond}1.2260 & \cellcolor{resultbest}0.6616 \\
\midrule
\multicolumn{4}{@{}l}{\textbf{\textit{FLUX.1}}} \\
\midrule
PSP~\cite{guimaraes2026inference} & \cellcolor{resultsecond}1.3476 & \cellcolor{resultsecond}1.4098 & \cellcolor{resultsecond}0.7405 \\
C-DTS-P & \cellcolor{resultbest}1.3513 & \cellcolor{resultbest}1.4102 & \cellcolor{resultbest}0.7422 \\
\bottomrule
\end{tabular*}
\endgroup
\end{table}

\subsection{Hyperparameter Analysis of \texorpdfstring{$\varepsilon$}{epsilon}}
\label{sec:epsilon-analysis}
The parameter $\varepsilon$ controls entropic regularization in the OT problem. As $\varepsilon$ approaches zero, the regularized solution approaches an unregularized optimal transport solution. Larger values make the conditional transport distributions more similar across source particles, approaching the shared reward-tilted marginal. We analyze $\varepsilon\in\{0.1,0.2,0.5,1.0\}$ using DTS on SDXL with the GenEval dataset.

As shown in \Cref{tab:epsilon-analysis}, the small values $\varepsilon=0.1$ and $0.2$ yield similar performance. Increasing $\varepsilon$ reduces both ImageReward and GenEval scores, particularly at $\varepsilon=1.0$. Very small values can cause numerical instability in Sinkhorn iterations~\cite{cuturi2013sinkhorn}, so we do not explore further reductions. We use $\varepsilon=0.2$ as a fixed default without further tuning.

\begin{table}[htbp]
\centering
\caption{Effect of entropic regularization $\varepsilon$ on DTS using SDXL with 4 particles on GenEval. The default is $\varepsilon=0.2$. We highlight the \protect\colorbox{resultbest}{top} and \protect\colorbox{resultsecond}{second} highest results within each metric.}
\label{tab:epsilon-analysis}
\begingroup
\small
\setlength{\tabcolsep}{3pt}
\renewcommand{\arraystretch}{1.15}
\begin{tabular*}{\columnwidth}{@{\extracolsep{\fill}}lcc@{}}
\toprule
$\varepsilon$ & GenEval$\uparrow$ & ImageReward$\uparrow$ \\
\midrule
0.2 (default) & \cellcolor{resultsecond}0.6615 & \cellcolor{resultbest}1.3352 \\
0.1 & \cellcolor{resultbest}0.6619 & \cellcolor{resultsecond}1.3304 \\
0.5 & 0.6607 & 1.3285 \\
1.0 & 0.6452 & 1.3196 \\
\bottomrule
\end{tabular*}
\endgroup
\end{table}

\subsection{Additional C-DTS Parameter Analysis}
\label{sec:cdts-hyperparameter-analysis}
We analyze the hyperparameters of C-DTS in \Cref{tab:cdts-parameter-analysis}. Compared with DTS in \Cref{tab:dts-parameter-cost-ablation}, C-DTS shows lower sensitivity to changes in reward sensitivity. Even with large $\beta$, C-DTS maintains stable reward alignment. We also observe reward hacking, as in DTS, with higher ImageReward accompanied by lower GenEval scores, further supporting the effectiveness of smoothing through $\alpha$. In future work, we will investigate adaptive selection of $\alpha$.

\begin{table}[H]
\centering
\caption{C-DTS hyperparameter analysis. Defaults are $\beta=1$ and $\alpha=0.25$. We highlight the \protect\colorbox{resultbest}{top} and \protect\colorbox{resultsecond}{second} highest results within each metric.}
\label{tab:cdts-parameter-analysis}
\begingroup
\footnotesize
\setlength{\tabcolsep}{2pt}
\renewcommand{\arraystretch}{1.05}
\begin{tabular*}{\columnwidth}{@{\extracolsep{\fill}}l*{5}{c}@{}}
\toprule
& (default) & \multicolumn{2}{c}{$\alpha$} & \multicolumn{2}{c}{$\beta$} \\
\cmidrule(lr){3-4}\cmidrule(l){5-6}
Metric & C-DTS & 0 & 0.1 & 5 & 10 \\
\midrule
ImageReward$\uparrow$ & 1.3361 & \cellcolor{resultsecond}1.3417 & \cellcolor{resultbest}1.3463 & 1.3295 & 1.3210 \\
GenEval$\uparrow$ & \cellcolor{resultbest}0.6598 & \cellcolor{resultsecond}0.6510 & 0.6475 & 0.6390 & 0.6476 \\
\bottomrule
\end{tabular*}
\endgroup
\end{table}

\subsection{SMC Variant of DTS}
\label{sec:smc-dts-experiment}
We further explore combining OT-steering with SMC. Following \Cref{sec:smc-variant}, we combine sequential importance weighting with transport-based conditional resampling to construct DTS(SMC). Specifically, we adopt the reward-tilted target distribution and MAX potential from FK-steering~\cite{singhal2025general}, and use geometric costs to couple weighted ancestors with equally weighted output particles. We use $\lambda=10$, matching FKD. Both $\lambda$ and $\beta$ control reward selectivity, but $\lambda$ acts on raw rewards whereas $\beta$ acts on z-score-normalized rewards; we therefore distinguish the two parameters. We compare DTS(SMC) with DTS on SDXL using the GenEval dataset.

As shown in \Cref{tab:smc-dts-comparison}, DTS(SMC) achieves reward alignment and GenEval performance close to DTS, showing that geometry-aware steering maintains stable performance under the SMC formulation. The main benefit of incorporating SMC is improved particle diversity. \Cref{tab:diversity-analysis} shows that DTS(SMC) achieves the highest LPIPS distance and lowest CLIP similarity among the compared variants, indicating greater variation across candidate images while maintaining comparable best-particle performance. In future work, we will further explore the integration of SMC and optimal transport to improve the balance between reward alignment and particle diversity.

\begin{table}[htbp]
\centering
\caption{Comparison of DTS and its SMC variant on the GenEval dataset (553 prompts). We report metrics for the final particle with the highest ImageReward. DTS results are from \Cref{tab:sdxl-main}. We highlight the \protect\colorbox{resultbest}{top} and \protect\colorbox{resultsecond}{second} highest results within each metric.}
\label{tab:smc-dts-comparison}
\begingroup
\small
\setlength{\tabcolsep}{3pt}
\renewcommand{\arraystretch}{1.15}
\begin{tabular*}{\columnwidth}{@{\extracolsep{\fill}}lcc@{}}
\toprule
Method & ImageReward$\uparrow$ & GenEval$\uparrow$ \\
\midrule
DTS & \cellcolor{resultbest}1.3352 & \cellcolor{resultbest}0.6615 \\
DTS(SMC) & \cellcolor{resultsecond}1.3292 & \cellcolor{resultsecond}0.6556 \\
\bottomrule
\end{tabular*}
\endgroup
\end{table}

\subsection{Diversity Analysis}
\label{sec:diversity-analysis}
We analyze particle diversity using the average pairwise LPIPS distance and CLIP similarity among the four generated images after steering. Higher LPIPS distance and lower CLIP similarity indicate greater diversity.

As shown in \Cref{tab:diversity-analysis}, repeated Max selection concentrates the particle population, yielding lower diversity than resampling. The performance gains in our main experiments are measured on the best particle for all compared methods, reflecting the inference-time scaling objective of improving the final selected image. C-DTS improves diversity through additional selection constraints, demonstrating its ability to regulate particle concentration. We observe that SMC resampling and potential design are closely associated with greater diversity, with DTS(SMC) yielding the most diverse particles among the compared methods. Compared with FKD under the same SMC settings, incorporating geometry further improves both diversity and final-particle performance (\Cref{tab:diversity-analysis,tab:smc-dts-comparison,tab:sdxl-main}), further supporting the effectiveness of our framework.

\begin{table}[H]
\centering
\caption{Diversity comparison with 4 particles after steering. We report average pairwise LPIPS distance and CLIP similarity.}
\label{tab:diversity-analysis}
\begingroup
\small
\setlength{\tabcolsep}{3pt}
\renewcommand{\arraystretch}{1.15}
\begin{tabular}{p{\dimexpr0.46\columnwidth-2\tabcolsep\relax}>{\centering\arraybackslash}p{\dimexpr0.27\columnwidth-2\tabcolsep\relax}>{\centering\arraybackslash}p{\dimexpr0.27\columnwidth-2\tabcolsep\relax}}
\toprule
Method & \shortstack{LPIPS\\distance$\uparrow$} & \shortstack{CLIP\\similarity$\downarrow$} \\
\midrule
DTS & 0.0888 & 0.9877 \\
C-DTS & 0.1134 & 0.9845 \\
DTS (Resample) & 0.1469 & 0.9774 \\
DTS(SMC) & 0.2190 & 0.9659 \\
\midrule
\textcolor{gray}{FKD} & \textcolor{gray}{0.2019} & \textcolor{gray}{0.9704} \\
\bottomrule
\end{tabular}
\endgroup
\end{table}

\subsection{OT Computation Time}
\label{sec:ot-computation-time}
\begin{table}[tbp]
\centering
\caption{OT plan computation time for SDXL~\cite{podell2024sdxl} and FLUX.1~\cite{flux2024}. We report the mean runtime with standard deviation over 200 runs, including reward normalization, marginal construction, cosine cost computation, and 100 Sinkhorn iterations.}
\label{tab:ot-computation-time}
\begingroup
\small
\setlength{\tabcolsep}{3pt}
\renewcommand{\arraystretch}{1.15}
\begin{tabular*}{\columnwidth}{@{\extracolsep{\fill}}rcc@{}}
\toprule
Particles $N$ & SDXL (ms) & FLUX.1 (ms) \\
\midrule
4   & $8.992\pm0.154$ & $8.920\pm0.021$ \\
8   & $8.941\pm0.047$ & $8.981\pm0.023$ \\
16  & $9.025\pm0.061$ & $8.987\pm0.043$ \\
32  & $8.976\pm0.054$ & $9.013\pm0.024$ \\
64  & $9.061\pm0.032$ & $9.047\pm0.026$ \\
128 & $9.039\pm0.143$ & $8.998\pm0.063$ \\
\bottomrule
\end{tabular*}
\endgroup
\end{table}

To evaluate the computational overhead of the OT module, we benchmark OT plan computation independently of image generation across particle counts. We use the latent configurations of SDXL and FLUX.1 at an image resolution of $1024\times1024$: each SDXL particle has shape $4\times128\times128$ in FP16, while each FLUX.1 particle uses a packed $4096\times64$ representation in FP32. We generate random latents and reward vectors with $N\in\{4,8,16,32,64,128\}$. The timed computation includes reward normalization and marginal construction, the pairwise cosine distance matrix, and 100 Sinkhorn iterations. All tests run on an NVIDIA A800 80GB PCIe GPU, with 20 warm-up runs followed by 200 measurements.

As shown in \Cref{tab:ot-computation-time}, OT plan computation takes approximately 9\,ms for both latent configurations, with little variation from 4 to 128 particles. The similar runtimes across the two configurations show that the larger FLUX.1 representation adds little measured cost to this module. Together with the end-to-end comparisons in \Cref{tab:sdxl-main,tab:flow-models-geneval}, these results support incorporating geometric transport into inference-time scaling with little additional computation.

\subsection{Additional Visualizations}
\label{sec:additional-visualizations}
\begin{figure*}[p]
\centering
\includegraphics[width=\textwidth,height=0.94\textheight,keepaspectratio]{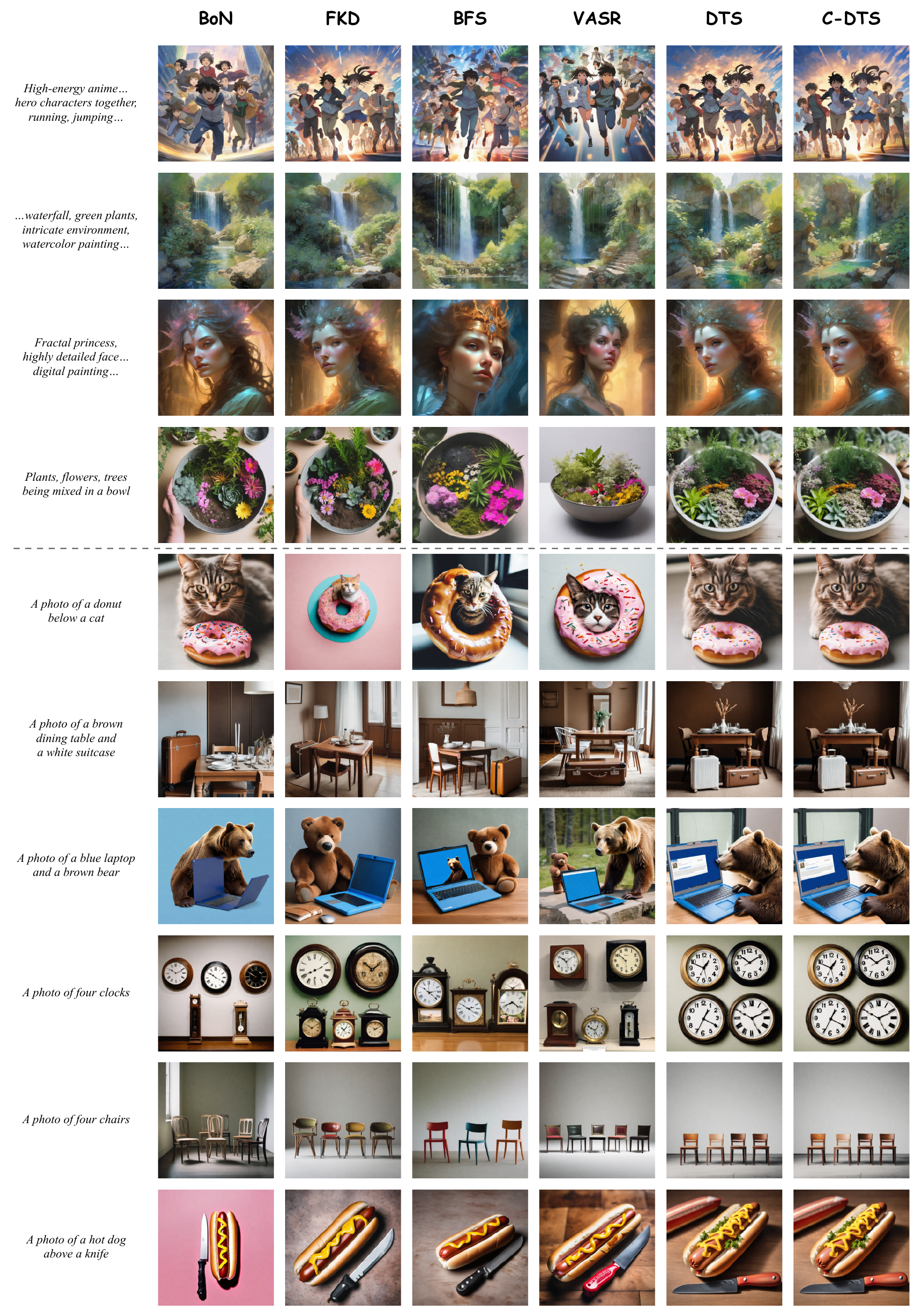}
\caption{Additional qualitative comparisons. Each row corresponds to a prompt shown on the left. Columns show results from BoN, FKD~\cite{singhal2025general}, BFS~\cite{zhang2026inference}, VASR~\cite{shekhar2026vasr}, DTS, and C-DTS, respectively.}
\label{fig:additional-visualizations}
\end{figure*}

\begin{figure*}[p]
\centering
\includegraphics[width=\textwidth]{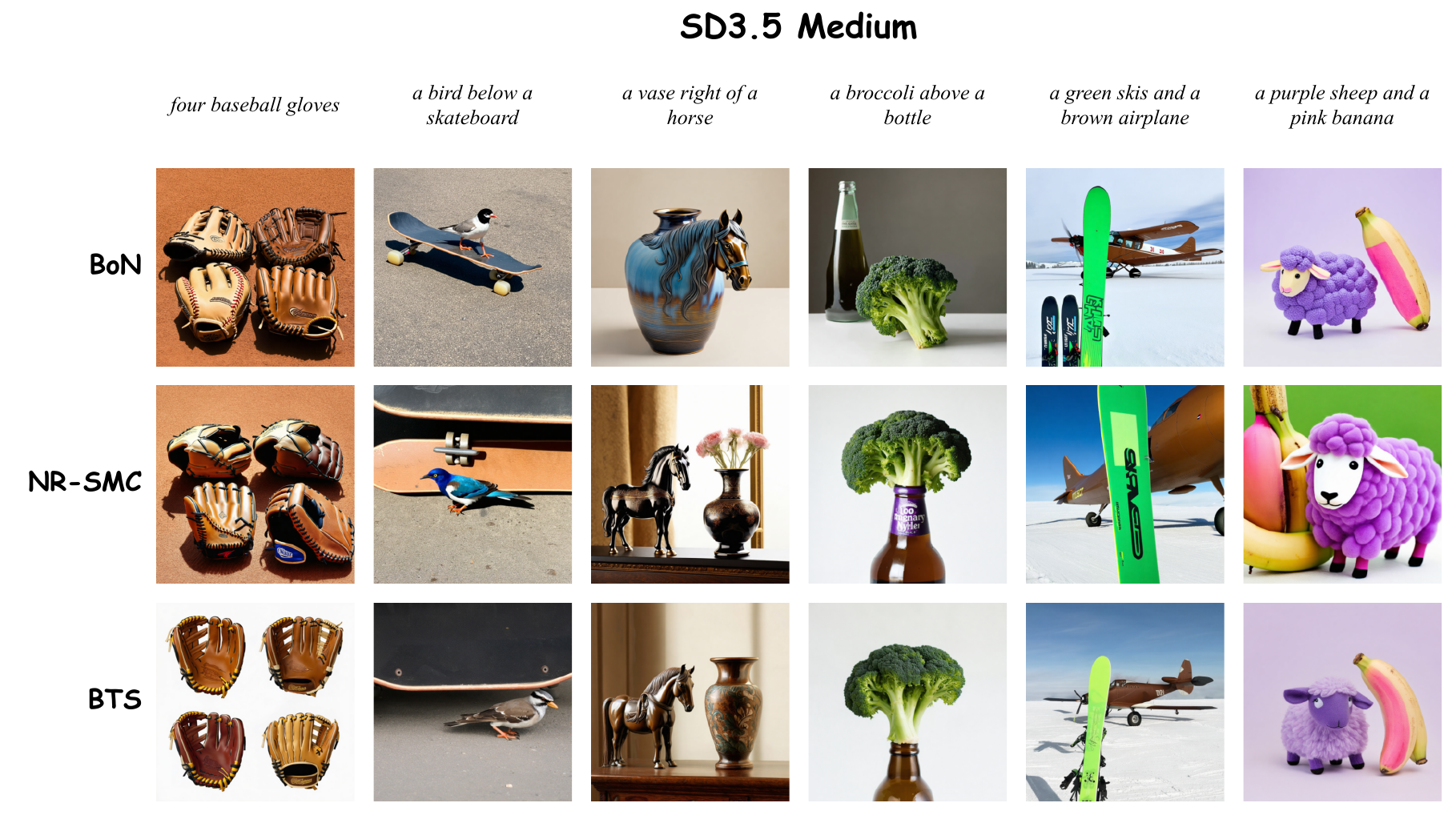}
\caption{Qualitative comparisons on SD3.5-Medium. Each column corresponds to a prompt shown above. Rows show results from BoN, NR-SMC, and BTS with elite retention, respectively.}
\label{fig:visualizations-sd35}
\end{figure*}

\begin{figure*}[p]
\centering
\includegraphics[width=\textwidth]{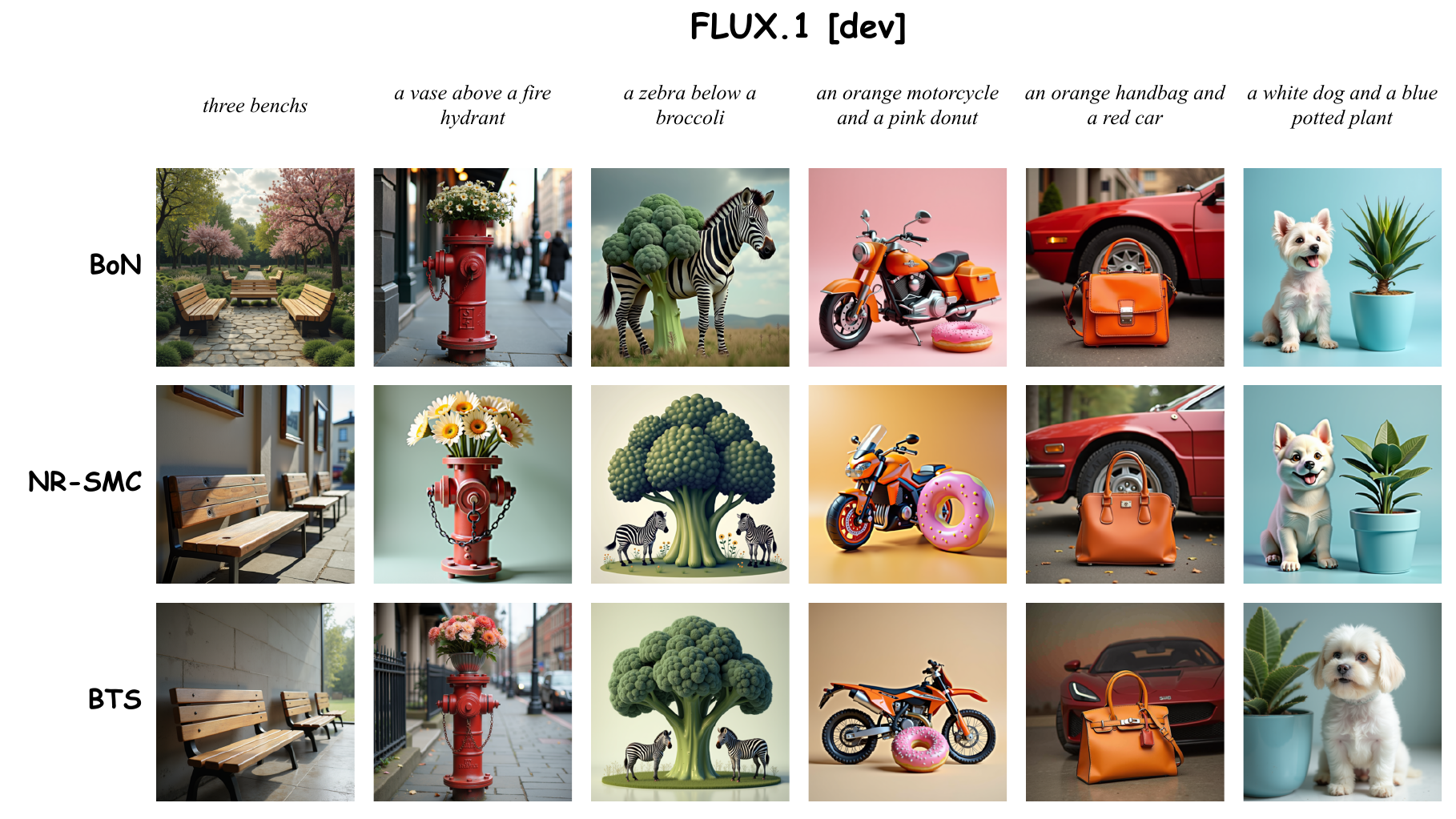}
\caption{Qualitative comparisons on FLUX.1 [dev]. Each column corresponds to a prompt shown above. Rows show results from BoN, NR-SMC, and BTS with elite retention, respectively.}
\label{fig:visualizations-flux1}
\end{figure*}

\begin{figure*}[p]
\centering
\includegraphics[width=\textwidth]{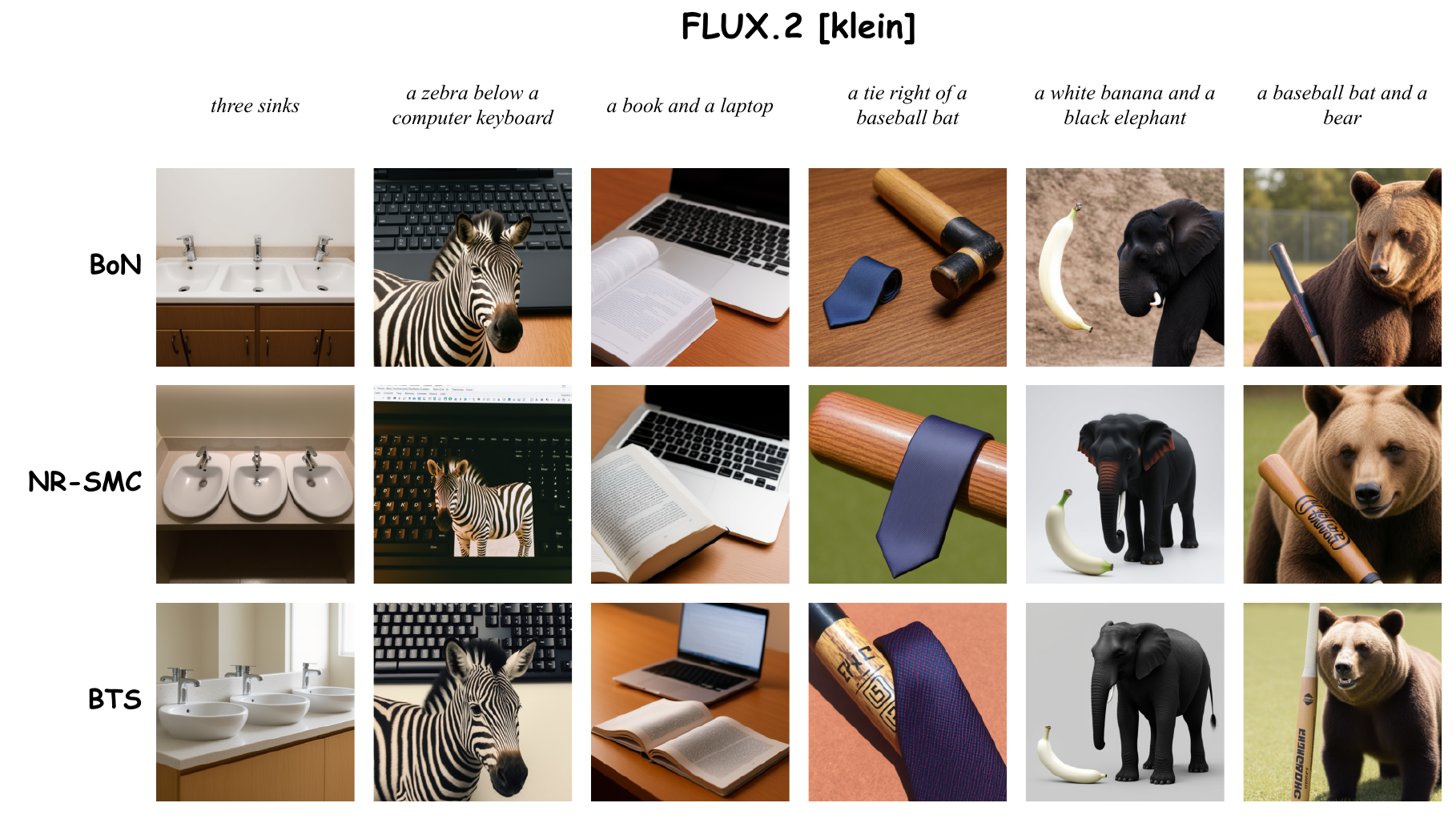}
\caption{Qualitative comparisons on FLUX.2 [klein]. Each column corresponds to a prompt shown above. Rows show results from BoN, NR-SMC, and BTS with elite retention, respectively.}
\label{fig:visualizations-flux2}
\end{figure*}

We further visualize the generated images in \Cref{fig:additional-visualizations,fig:visualizations-sd35,fig:visualizations-flux1,fig:visualizations-flux2} to complement the quantitative evaluations. \Cref{fig:additional-visualizations} compares DTS and C-DTS with BoN, FKD, BFS, and VASR across prompts describing varied visual styles and compositional requirements. \Cref{fig:visualizations-sd35,fig:visualizations-flux1,fig:visualizations-flux2} compare BTS with BoN and NR-SMC on SD3.5 Medium, FLUX.1 [dev], and FLUX.2 [klein], respectively. The examples cover object counting, spatial relationships, and color binding, allowing direct inspection of whether the generated images preserve the objects and attributes specified by each prompt. Together, these comparisons illustrate how OT-steering affects visual appearance and compositional fidelity across different generative backbones, providing qualitative support for the quantitative results.

\end{document}